\pdfoutput=1
\documentclass{iopjournal}
\usepackage{amsmath,amssymb}
\usepackage{multirow}
\usepackage{booktabs}

\begin{document}

\articletype{Preprint}
\title{Transfer Learning of Plasma Dynamics Models across Tokamaks via Explicit--Latent Representations}

\author{Shenxinkai Zheng$^1$, Niannian Wu$^1$, Qianyun Dong$^1$, Rongpeng Li$^1$, Yihang Chen$^2$, Bo Li$^2$, Muwen He$^2$, Zhengyuan Chen$^3$, Siqi Ding$^3$, Guoyang Shi$^3$, Xuanhe Wang$^3$, Jianguo Chen$^3$, Hanyue Zhao$^3$, Wulyv Zhong$^2$, Zhifeng Zhao$^{4,1}$}

\affil{$^1$Zhejiang University, Hangzhou 310058, China}
\affil{$^2$Southwestern Institute of Physics, Chengdu 610043, China }
\affil{$^3$ENN Science \& Technology Development Co., Ltd, Langfang 065001, China}
\affil{$^4$Zhejiang Lab, Hangzhou 311500, China}

\email{lirongpeng@zju.edu.cn}

\keywords{Tokamak; Plasma dynamics modelling; Cross-device transfer learning; Data-efficient learning; Model predictive control;}

\begin{abstract}
Data-driven dynamical models are increasingly vital for predicting coupled plasma--actuator evolution and enabling model-based magnetic control in tokamaks. However, training reliable multi-step predictive models from scratch requires extensive experimental discharges, and transferring learned dynamics across tokamaks is hindered by heterogeneous magnetic field coil configurations and distinct plasma response time scales. Here, we develop a modular explicit-latent predictive architecture inspired by the Joint-Embedding Predictive Architecture (JEPA) for cross-tokamak plasma dynamics modeling and trajectory planning. The model retains eight core plasma equilibrium and shaping observables in explicit physical coordinates while mapping variable-channel coil currents and control voltages into fixed-dimensional latent spaces via token-based encoders. By jointly supervising next-step physical states and exponential moving average coil-current representations, the architecture achieves stable autoregressive rollouts over extended horizons without reconstructing high-dimensional actuator signals. Pretraining on $1,022$ discharges from the conventional tokamak HL-3 ($17$ actuator channels) and adapting to the spherical tokamak EXL-50U ($11$ actuator channels), we find transferring only the shared actuator encoders and relearning the transition dynamics achieves consistent positive transfer across all eight evaluated observables at the $500$ ms horizon. Furthermore, such encoder-only transfer adapted with just $10$ target discharges obtains mean prediction accuracy comparable to training from scratch on the full $207$-discharge pool, and consistently surpasses it from $20$ discharges onward. Finally, integrating an ensemble of adapted models into an uncertainty-aware, retrieval-based model predictive control framework enables effective radial position regulation on EXL-50U, with $200$ ms open-loop replay in a nonlinear free-boundary equilibrium solver confirming concurrent preservation of the $500$ kA plasma current flat-top and global shaping equilibrium.
\end{abstract}

\section{Introduction}
Accurate control of plasma position, shape, and current is essential for maintaining magnetohydrodynamic (MHD) stability, optimizing divertor heat-flux handling, and achieving high-performance operating regimes in tokamaks \cite{Ariola2008,Humphreys2007}. Because magnetic configuration control relies on multiple poloidal field (PF) coils governed by strongly coupled, nonlinear plasma--conductor electromagnetics, anticipating the multi-step plasma response to actuator commands is a central prerequisite for advanced model-based control. While physics-based linearized response models have long underpinned tokamak magnetic control design \cite{Coutlis1999,Albanese1998}, 
high-fidelity free-boundary equilibrium solvers remain computationally prohibitive for real-time trajectory optimization. Consequently, fast and accurate dynamical models capable of rolling out plasma evolution over finite prediction horizons have become critical for enabling model predictive control (MPC) \cite{Maljaars2015,Abbate2021} and reinforcement learning (RL) controllers \cite{Degrave2022,Seo2024,Wu2025,Wu2026ZeroShot}.

Data-driven modeling provides a compelling alternative to first-principles approaches by learning plasma response dynamics directly from experimental discharges. Early efforts employed linear system identification to construct control-oriented state-space models around nominal equilibria; for example, Wang \textit{et al.}\ \cite{Wang2018} identified a plasma shape and position response model on EAST from PF coil currents and measured control errors. To capture nonlinear dynamics across broader operating regimes, deep neural networks and recurrent architectures have been increasingly adopted for multi-step plasma state prediction \cite{Abbate2021,Char2023}. Yang \textit{et al.}\ \cite{Yang2020Position,Yang2020Vertical} developed long short-term memory (LSTM) networks to predict horizontal and vertical plasma displacements on HL-2A. More recently, Wu \textit{et al.}\ \cite{Wu2025} constructed a multivariable autoregressive dynamics model on HL-3 that jointly predicts plasma current, shape and position parameters, and coil currents from historical states and voltage commands to support RL-based magnetic control, complementing parallel advances in RL-driven profile and $\beta_p$ control \cite{Zhang2024,Seo2024}. Despite their success on individual devices, these models are inherently tied to a fixed actuator dimensionality and device geometry. Nevertheless, developing a reliable deep dynamics model from scratch requires extensive experimental discharges covering diverse actuator excitations, which are rarely available during the early commissioning of a new tokamak or after major hardware upgrades. 

Transfer learning offers a promising pathway to mitigate this data bottleneck by leveraging representations learned from mature source devices. In fusion research, cross-machine knowledge transfer has been explored primarily in disruption prediction \cite{KatesHarbeck2019,Zhu2021}. Notably, Zheng \textit{et al.}\ \cite{Zheng2023} demonstrated parameter-based transfer learning from J-TEXT to EAST using limited target discharges, and Shen \textit{et al.}\ \cite{Shen2024} incorporated physics-guided feature extraction with domain adaptation to bridge inter-machine distribution shifts. However, transferring an autoregressive dynamical model for magnetic control poses fundamentally different challenges from cross-tokamak disruption classification. Rather than mapping \emph{aligned} diagnostic time series to a scalar disruption probability \cite{KatesHarbeck2019,Zhu2021,Zheng2023,Shen2024}, a control-oriented dynamics model must continuously roll out multidimensional plasma states conditioned on heterogeneous magnetic actuator inputs. Variations in PF coil geometry, channel counts, power-supply characteristics, and vessel eddy-current time scales directly alter both the actuator input space and the underlying state-transition operator. Under such structural and dynamical shifts, indiscriminately transferring all pretrained parameters can induce severe negative transfer \cite{Wang2019}. These challenges motivate a modular investigation of cross-device dynamics transfer—specifically, dissecting whether a shared latent representation of magnetic actuation can be effectively reused while device-specific transition dynamics are adapted from limited target-device data.

In this work, we develop a modular explicit-latent predictive architecture for cross-tokamak plasma dynamics modeling and control-oriented trajectory planning. The proposed architecture integrates explicit physical observables with learned latent representations of heterogeneous magnetic actuators within a Joint-Embedding Predictive Architecture (JEPA) formulation~\cite{Balestriero2025,Maes2026}. Eight core plasma equilibrium and shape parameters—radial and vertical positions ($R$ and $Z$), plasma current ($I_p$), minor radius ($a$), elongation ($\kappa$), upper and lower triangularities ($\delta_{u}$ and $\delta_{d}$), and loop voltage ($V_\mathrm{loop}$)—are retained explicitly in physical coordinates to enable direct trajectory supervision and control objective evaluation. Concurrently, separate token-based encoders equipped with device-shared multilayer perceptrons (MLPs) and device-specific output projections map variable-channel coil currents and voltage commands ($I_c$ and $U$) into fixed $64$-dimensional latent spaces respectively. Afterward, the concatenation of the $64$-dimensional coil-current and the $8$ explicit plasma observables forms a $72$-dimensional structured state, while the voltage latent serves as the external control action driving a three-layer gated recurrent unit (GRU) backbone \cite{Cho2014GRU}. By jointly supervising next-step physical states and exponential moving average (EMA) coil-current representations, the trained model provides multi-step autoregressive rollouts of coupled plasma--actuator dynamics without reconstructing high-dimensional actuator signals.
Finally, we pretrain a source model on $1,022$ discharges from the conventional tokamak HL-3 ($17$ actuator channels) and subsequently transfer the learned modules to the spherical tokamak EXL-50U ($11$ actuator channels) across diverse target training budgets. Our experiments show that at the $500$ ms prediction horizon, an actuator \textit{encoder-only} transfer strategy, adapted with only $10$ target discharges, matches the accuracy of training from scratch on the entire $207$-discharge pool. Meanwhile, evaluations on the nonlinear free-boundary equilibrium solver MEQ/FGE of EXL-50U~\cite{Heiss2026FGE,Ding2026EXL50UFGE} confirm that the transferred model-based receding-horizon MPC framework synthesizes physically valid multi-channel voltage trajectories that achieve radial position regulation while sustaining global equilibrium.



In summary, the main contributions of this study are threefold:
\begin{itemize}
    \item We design a token-based explicit-latent world model that maps heterogeneous CS and PF coil configurations into a unified latent space while retaining core plasma observables in physical coordinates, enabling accurate multi-step autoregressive rollouts without actuator signal reconstruction.
    \item Through systematic five-mode ablations between HL-3 and EXL-50U, we reveal a fundamental horizon-dependent trade-off between reusing pretrained transition dynamics at short horizons and relearning target dynamics atop transferred actuator encoders at long horizons, 
    reducing target-data requirements by an order of magnitude across sampling protocols.
    \item We integrate the adapted world-model ensemble into a retrieval-based, uncertainty-aware MPC framework and verify in a nonlinear MEQ/FGE solver~\cite{Heiss2026FGE,Ding2026EXL50UFGE} that radial position regulation concurrently sustains global plasma current and shaping equilibria over a $200$ ms flat-top window.
\end{itemize}
The remainder of this paper is organized as follows. Section~2 describes the dataset construction, the explicit-latent architecture, and the cross-device adaptation protocol. Section~3 presents the experimental results on HL-3 and EXL-50U, while Section~4 concludes the paper.
\section{Methods}

\subsection{Dataset and Problem Formulation}
\label{sec:dataset}
The dataset used in this study is collected from two tokamak devices with distinct operational and geometric configurations: HL-3 and EXL-50U. Developed by the Southwestern Institute of Physics (SWIP), HL-3 is an advanced conventional tokamak with a major radius of $R = 1.78\text{ m}$, a minor radius of $a = 0.65\text{ m}$, and an aspect ratio of approximately 2.8, designed for plasma currents of $2.5\text{--}3\text{ MA}$ and toroidal fields of $2.2\text{--}3\text{ T}$~\cite{Zhong2024}. In contrast, EXL-50U, developed by the ENN Energy Research Institute, is a spherical tokamak with a major radius of $0.6\text{--}0.8\text{ m}$, an aspect ratio of $1.4\text{--}1.85$, a toroidal field of $1.0\text{--}1.2\text{ T}$, and a plasma current up to $1\text{ MA}$~\cite{Liang2026}.
\begin{table}[!t]
  \centering
  \caption{A summary of the variables for cross-device model training.}
  \label{tab:training-variables}
  \renewcommand{\arraystretch}{1.15}
  \begin{tabular}{@{}c c c c c p{0.40\textwidth}@{}}
    \hline
    Variable & Unit & \multicolumn{2}{c}{Channels} & Role
    & Description \\
    \cline{3-4}
    & & HL-3 & EXL-50U & & \\
    \hline
    $I_p$ & kA & 1 & 1 & state & Plasma current \\
    $a$ & m & 1 & 1 & state & Minor radius \\
    $\kappa$ & dimensionless & 1 & 1 & state & Elongation \\
    $\delta_{u}$ & dimensionless & 1 & 1 & state & Upper triangularity \\
    $\delta_{d}$ & dimensionless & 1 & 1 & state & Lower triangularity \\
    $R$ & m & 1 & 1 & state & Radial position of plasma geometric center \\
    $Z$ & m & 1 & 1 & state & Vertical position of plasma geometric center \\
    $V_{\mathrm{loop}}$ & V & 1 & 1 & state & Loop voltage \\
    $I_c$ & A & 17 & 11 & state & Coil current \\
    $U$ & V & 17 & 11 & action & Coil voltage \\
    
    \hline
    \end{tabular}
\end{table}

The source dataset comprises $1,136$ valid discharges (shots \#1952--\#11908) from HL-3, including $13$, $880$, and $243$ discharges with plasma-current flat-top levels of $400$, $500$, and $600$ kA, respectively, while failed and major-disruption discharges are excluded. The target dataset comprises $296$ valid discharges (shots \#14800--\#18122) from EXL-50U, all featuring a stable $500$ kA flat-top. As summarized in Table~\ref{tab:training-variables}, both datasets record eight common physical observables representing the plasma state $s_{t,j}^{\mathrm{raw}}$: plasma current ($I_p$), minor radius ($a$), elongation ($\kappa$), upper and lower triangularities ($\delta_{u}$ and $\delta_{d}$), radial and vertical positions of the geometric center ($R$ and $Z$), and loop voltage ($V_{\mathrm{loop}}$). In contrast, magnetic actuators differ substantially between devices, comprising $17$ and $11$ coil-current and voltage channels for HL-3 and EXL-50U, respectively. This setup allows a consistent physical state description while accommodating device-specific actuator configurations.

To account for numerical scale variations across variables and operating devices, a consistent normalization procedure is applied using device-specific statistics estimated from training trajectories. For the eight physical state variables, the normalized value of channel $j$ at time $t$ is defined as
\[
s_{t,j} = \frac{s_{t,j}^{\mathrm{raw}} - b_j}{c_j},
\]
where $b_j$ is the 10th percentile pooled from all training time samples to suppress outliers, and $c_j$ is the median of channel-wise standard deviations computed per training trajectory. For variable-channel magnetic coil currents $I_{i,t}^{\mathrm{raw}}$ and voltage commands $U_{i,t}^{\mathrm{raw}}$, a scaling is applied and yields:
\[
I_{i,t} = \frac{I_{i,t}^{\mathrm{raw}}}{S_{I,i}}, \quad U_{i,t} = \frac{U_{i,t}^{\mathrm{raw}}}{S_{U,i}},
\]
where the scaling factors $S_{I,i} = \max_t I_{i,t}^{\mathrm{raw}} - \min_t I_{i,t}^{\mathrm{raw}}$ and $S_{U,i} = \max_t U_{i,t}^{\mathrm{raw}} - \min_t U_{i,t}^{\mathrm{raw}}$ are determined by the global range of each channel over the training set. Unless otherwise specified, variables hereafter denote their normalized values.
\subsection{Explicit–Latent Predictive Architecture}
\begin{figure}[t]
  \centering
  \includegraphics[width=\textwidth]{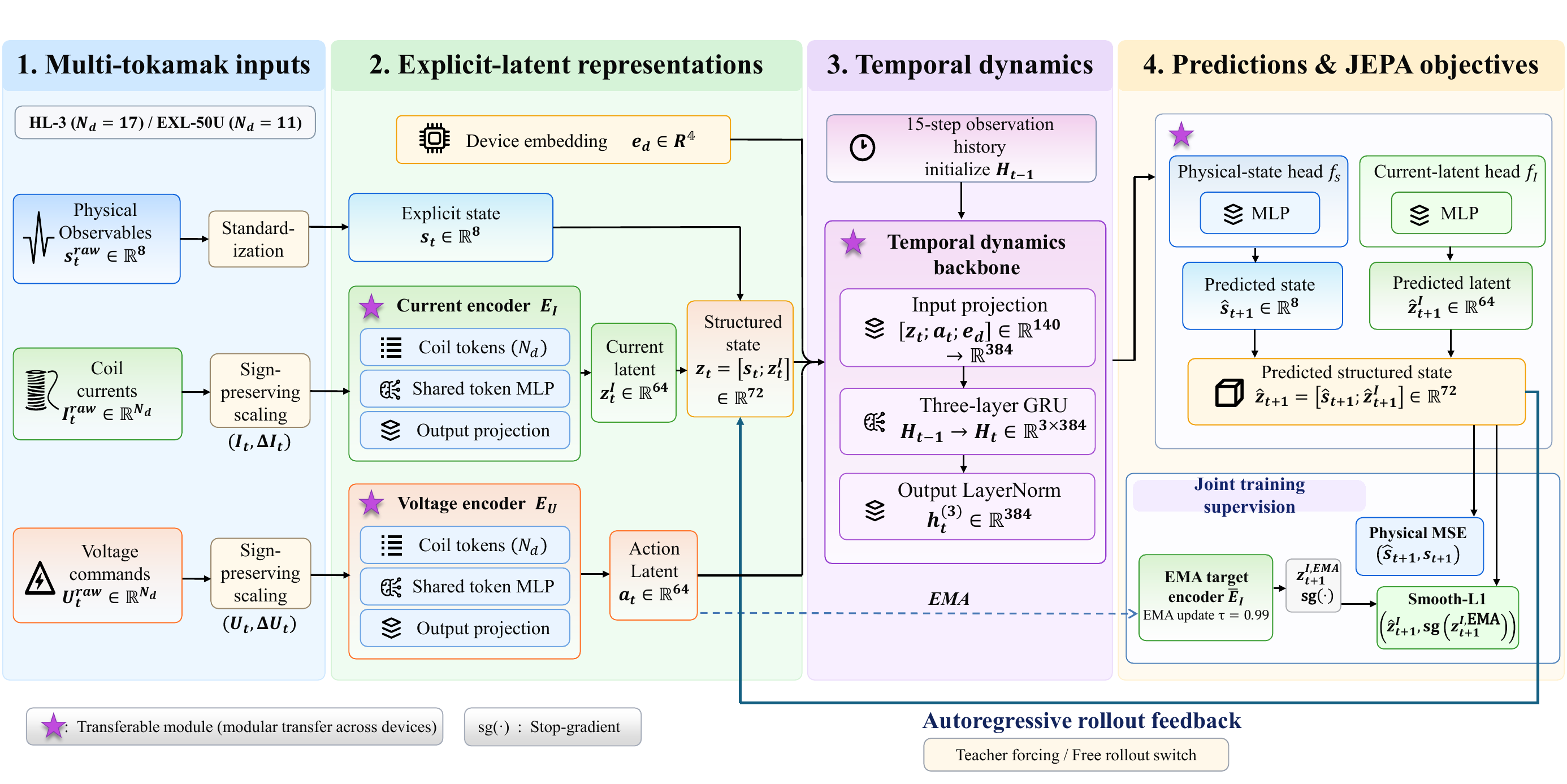}
  \vspace{-.5cm}
  \caption{\textbf{Overview of the proposed explicit-latent predictive architecture.} (1) Eight physical observables $s_t^{\mathrm{raw}}$ and variable-channel magnetic actuator signals ($I_t^{\mathrm{raw}}, U_t^{\mathrm{raw}}$) are standardized using device-specific training statistics. (2) While normalized physical states $s_t$ are retained explicitly, coil currents and control voltages are mapped into latent representations ($z_t^I$ and $a_t$) via token-based encoders ($E_I$ and $E_U$) to form the structured state $z_t = [s_t; z_t^I]$. (3) Conditioned on a 15-step observation history ($H_{t-1}$) and device embedding $e_d$, the temporal dynamics backbone updates the three-layer GRU state to extract $h_t^{(3)}$. (4) Two readout heads ($f_s$ and $f_I$) predict $\hat{s}_{t+1}$ and $\hat{z}_{t+1}^I$ for closed-loop autoregressive rollout, supervised jointly via physical-state MSE and stop-gradient ($\mathrm{sg}(\cdot)$) EMA target alignment ($\bar{E}_I$). Purple stars indicate transferable modules across devices.}
\label{fig:fig1}
\end{figure}

To capture plasma shape dynamics while facilitating cross-device knowledge transfer, we adopt an explicit-latent JEPA framework~\cite{Balestriero2025,Maes2026} to model the coupled plasma--actuator system. The eight physical state variables listed in Table~\ref{tab:training-variables} are retained explicitly in physical coordinates to provide direct, interpretable supervision of plasma evolution. Concurrently, high-dimensional coil currents and control voltages are mapped into compact latent spaces tailored for multi-step autoregressive rollout, bypassing the need for computationally intensive signal reconstruction. 
An overview of the complete architecture is shown in Fig.~\ref{fig:fig1}.

\subsubsection{Explicit physical states and learned actuator representations}

Following normalization, the eight plasma observables are concatenated to form the explicit physical state vector $s_t \in \mathbb{R}^8$, which is directly predicted and supervised in physical coordinates.
\begin{figure}[t]
  \centering
  \includegraphics[width=\textwidth]{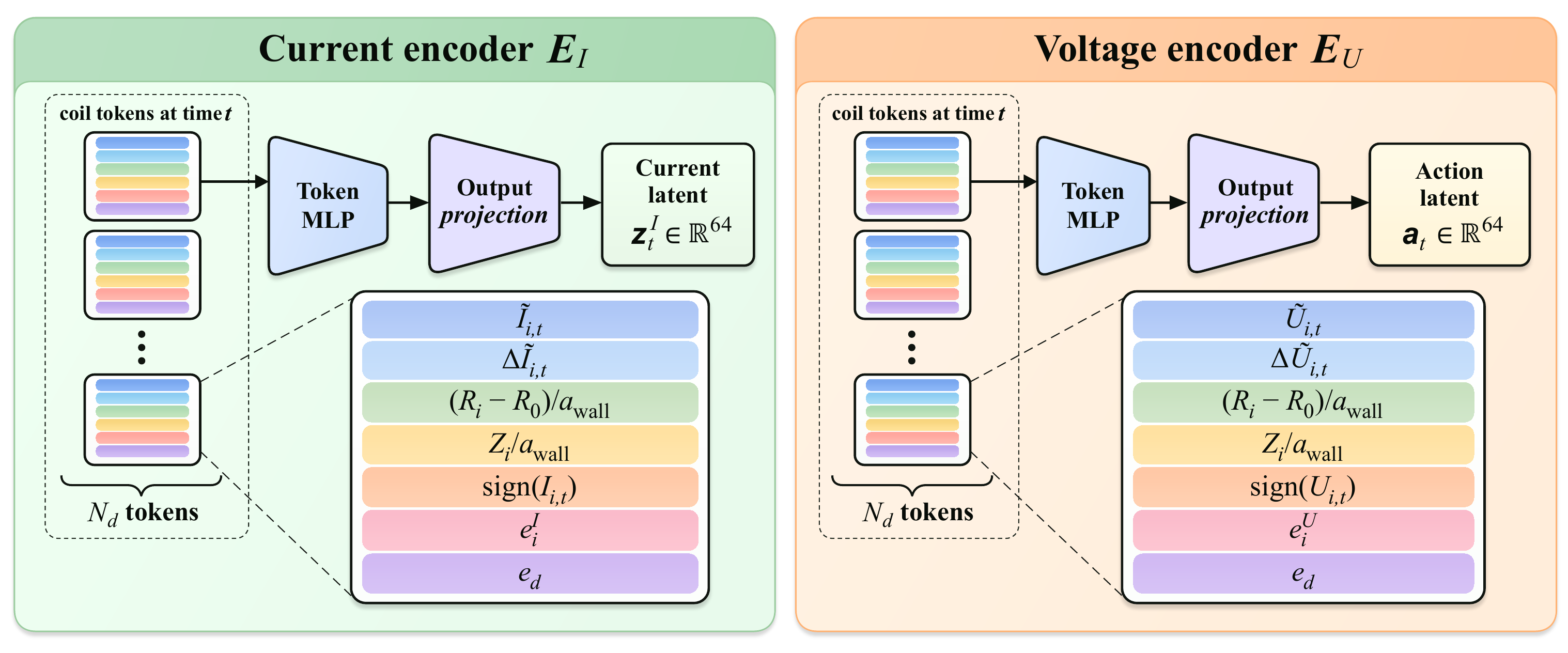}
  \caption{\textbf{Token-based actuator representation learning for coil-current and voltage inputs.} For a device with $N_d$ actuator channels, coil-wise tokens are constructed at time $t$ from normalized signals, temporal differences, normalized coil geometry, signal polarity, coil-identity embeddings, and the device embedding. A shared token MLP followed by a device-specific output projection maps the $N_d$ tokens into a fixed-dimensional current latent $z_t^I \in \mathbb{R}^{64}$ and action latent $a_t \in \mathbb{R}^{64}$.}
  \label{fig:fig2}
\end{figure}
To accommodate heterogeneous actuator configurations across tokamaks ($N_d = 17$ channels on HL-3 and $N_d = 11$ on EXL-50U), the dimensions of coil currents $I_t = \{I_{i,t}\}_{i=1}^{N_d}$ and control voltages $U_t = \{U_{i,t}\}_{i=1}^{N_d}$ shall be aligned. As shown in Fig.~\ref{fig:fig2}, at each time step $t$, each coil channel $i \in \{1, \dots, N_d\}$ is represented as a token combining the normalized signal $I_{i,t}$ (or $U_{i,t}$), its one-step temporal difference $\Delta I_{i,t} = I_{i,t} - I_{i,t-1}$ (or $\Delta U_{i,t}$), the normalized poloidal coil coordinates $(R_i - R_0)/a_{\mathrm{wall}}$ and $Z_i/a_{\mathrm{wall}}$\footnote{$R_0$ and $a_{\mathrm{wall}}$ refer to the device major radius and the limiter minor radius, respectively.}, the signal polarity $\mathrm{sign}(I_{i,t})$ (or $\mathrm{sign}(U_{i,t})$), a learnable coil-identity embedding $e_i^I \in \mathbb{R}^2$ (or $e_i^U \in \mathbb{R}^2$) to distinguish individual coil roles (e.g., central solenoid versus specific poloidal field coils) beyond their geometric coordinates, and a device embedding $e_d \in \mathbb{R}^4$, forming a fixed $11$-dimensional per-coil token. Within each encoder, a device-shared token MLP is applied independently to each coil token without zero-padding, mapping $\mathbb{R}^{11} \to \mathbb{R}^{32}$. The resulting $N_d$ channel embeddings are then flattened in a fixed coil order into a $32N_d$-dimensional vector ($544$ for HL-3 and $352$ for EXL-50U) and mapped by a device-specific linear output projection ($32N_d \to 64 \to 64$) to yield $64$-dimensional actuator representations:
\begin{equation}
z_t^I = E_I(I_t, \Delta I_t) \in \mathbb{R}^{64}, \quad a_t = E_U(U_t, \Delta U_t) \in \mathbb{R}^{64},
\label{eq:latent_embedding}
\end{equation}
where $E_I$ and $E_U$ denote the current and voltage encoders, respectively, and encompass a linear layer, layer normalization, and Mish activation~\cite{misra2020mish}.
Afterward, the coil-current latent $z_t^I$, which captures the internal magnetic actuator state, is concatenated with the explicit plasma state to form the structured predictive state:
\[
z_t = [s_t; z_t^I] \in \mathbb{R}^{72}.
\]
Meanwhile, the voltage latent $a_t$ serves as the external control action, which—together with $z_t$ and the device embedding $e_d$—drives the temporal transition dynamics.

\subsubsection{Temporal dynamics and prediction heads}
To capture history-dependent plasma evolution before autoregressive rollout starting at step $t_0$, the three-layer GRU dynamics backbone is first initialized over a preceding observation window of $L = 15$ time steps ($\tau = t_0 - L, \dots, t_0 - 1$). At each step, the structured state $z_\tau \in \mathbb{R}^{72}$, action embedding $a_\tau \in \mathbb{R}^{64}$, and device embedding $e_d \in \mathbb{R}^{4}$ are concatenated into a $140$-dimensional input vector and mapped to $384$ dimensions via an input projection $\phi_{\mathrm{in}}$ (comprising a linear layer, layer normalization, and Mish activation). Starting from a zero hidden state $\mathbf{0}$, the initial recurrent hidden state $H_{t_0 - 1}$ is obtained by processing this 15-step observation history:
\begin{equation*}
H_{t_0 - 1} = \mathrm{GRU}\!\left(\left\{\phi_{\mathrm{in}}([z_\tau; a_\tau; e_d])\right\}_{\tau = t_0 - L}^{t_0 - 1}, \mathbf{0}\right) \in \mathbb{R}^{3 \times 384}.
\end{equation*}
During subsequent multi-step prediction ($t = t_0, t_0 + 1, \dots$), the recurrent state is updated sequentially at each step:
\begin{equation*}
H_t = \mathrm{GRU}\!\left(\phi_{\mathrm{in}}([z_t; a_t; e_d]), H_{t-1}\right),
\end{equation*}
where the state input $z_t$ is supplied either from ground-truth observations (during teacher-forced training) or from the preceding step's prediction $\hat{z}_t$ (during autoregressive rollout).

Let $h_t^{(3)} \in \mathbb{R}^{384}$ denote the final-layer hidden state extracted from $H_t$. Passing $h_t^{(3)}$ through an output layer normalization yields $\tilde{h}_t = \phi_{\mathrm{out}}(\mathrm{LayerNorm}(h_t^{(3)})) \in \mathbb{R}^{256}$, from which two prediction heads generate the next-step physical state and coil-current latent representation:
\begin{equation}
\label{eq:prediction_heads}
\hat{s}_{t+1} = f_s\!\left(\tilde{h}_t^{(3)}\right) \in \mathbb{R}^{8}, \quad \hat{z}_{t+1}^{I} = f_I\!\left(\tilde{h}_t^{(3)}\right) \in \mathbb{R}^{64},
\end{equation}
where $f_s$ and $f_I$ share a $384 \to 256$ linear layer, layer normalization, and Mish activation, but differ in their respective final linear readout layers. The predicted components are then concatenated to form the next structured state for closed-loop autoregressive feedback:
\[
\hat{z}_{t+1} = \left[\hat{s}_{t+1}; \hat{z}_{t+1}^I\right] \in \mathbb{R}^{72},
\]
while the updated hidden state $H_t$ propagates temporal context across the rollout horizon.

\subsubsection{Joint physical and representation prediction objectives}

To train the model end-to-end, the predictions generated in Eq.~\eqref{eq:prediction_heads} are supervised through a joint objective combining explicit physical-state regression with latent actuator representation prediction. While the predicted physical state $\hat{s}_{t+1}$ is directly constrained against the normalized plasma observables $s_{t+1}$, the predicted coil-current latent $\hat{z}_{t+1}^I$ is aligned with a target embedding extracted from the next-step measured coil currents.

Following the JEPA framework, we maintain a target current encoder $\bar{E}_I$ alongside the online current encoder $E_I$ to provide stable representation targets without explicitly reconstructing the coil-current signals. Sharing the identical architecture as $E_I$, the parameters $\bar{\theta}_I$ of the target encoder are updated from the online parameters $\theta_I$ via an EMA:
\begin{equation}
\bar{\theta}_I \leftarrow \tau \bar{\theta}_I + (1 - \tau)\theta_I, \quad \tau = 0.99.
\label{eq:ema_update}
\end{equation}
At each step, the EMA target encoder maps the observed coil currents at $t+1$ into the target latent representation:
\[
z_{t+1}^{I,\mathrm{EMA}} = \bar{E}_I(I_{t+1}, \Delta I_{t+1}) \in \mathbb{R}^{64}.
\]

Combining the physical-state mean squared error with a Smooth-$\mathrm{L}_1$ representation loss~\cite{girshick2015fast} yields the per-step joint training objective:
\begin{equation}
\mathcal{L}_t = \mathrm{MSE}(\hat{s}_{t+1}, s_{t+1}) + \lambda_I \, \mathrm{SmoothL1}\!\left(\hat{z}_{t+1}^I, \, \mathrm{sg}\!\left(z_{t+1}^{I,\mathrm{EMA}}\right)\right), \quad \lambda_I = 0.1,
\label{eq:joint_loss}
\end{equation}
where $\mathrm{sg}(\cdot)$ denotes the stop-gradient operator, which blocks gradient backpropagation through the target branch. Optimizing Eq.~\eqref{eq:joint_loss} simultaneously anchors the explicit plasma trajectory to physical measurements and regularizes the latent actuator dynamics required for closed-loop autoregressive rollout.

\subsection{Source Training and Cross-Device Adaptation}
\subsubsection{Source-model training}
\label{sec:source_training}
Because HL-3 serves exclusively as the source pretraining domain while final cross-device generalization is evaluated on a strictly held-out target test set, described in Section~\ref{sec:dataset}, the $1,136$ HL-3 discharges are partitioned in a $9:1$ ratio into $1,022$ training and $114$ validation discharges. Training is conducted on continuous trajectory chunks of up to $512$ time steps. At the start of each chunk, the GRU hidden states are reset and initialized using the preceding $15$-step observation history before optimizing the joint objective in Eq.~\eqref{eq:joint_loss}.

To bridge one-step supervision and multi-step autoregressive rollout, we apply a scheduled teacher-forcing curriculum~\cite{bengio2015scheduled} that linearly decays the teacher-forcing probability from $1.0$ to $0.0$ over the first $50$ epochs. At each step, a binary decision is sampled independently per trajectory in the batch to supply either the observed structured state $z_t$ or the preceding prediction $\hat{z}_t$ as the recurrent input. The model is optimized for $140$ epochs using Adam with a maximum batch size of $128$ chunks, BF16 mixed precision, and global gradient norm clipping at $1.0$. The learning rate (LR) warms up linearly to a peak of $5 \times 10^{-4}$ over the first three epochs and subsequently decays to $5 \times 10^{-5}$ following a cosine schedule.

Across both HL-3 and EXL-50U, checkpoint selection and final predictive evaluation follow a unified multi-start rollout protocol. For each discharge $i \in \{1, \dots, N\}$, a set of rollout starting steps $\mathcal{T}_i$ is constructed by sampling time steps at fixed intervals along the trajectory. At each starting step $t \in \mathcal{T}_i$, the GRU hidden states are initialized using the preceding $L$-step observation history, after which the model rolls out autoregressively for $H$ steps by feeding back the predicted structured state $\hat{z}_{t+k}$ in Eq.~\eqref{eq:prediction_heads} while supplying the recorded voltage embeddings $a_{t+k}$ in Eq.~\eqref{eq:latent_embedding} as external control inputs. Rollout accuracy on the eight normalized physical states is quantified by the equal-shot normalized MSE:
\begin{equation}
\mathrm{NMSE}_H = \frac{1}{N} \sum_{i=1}^{N} \frac{1}{|\mathcal{T}_i|} \sum_{t \in \mathcal{T}_i} \left( \frac{1}{8H} \sum_{k=1}^{H} \left\| \hat{s}_{i,t+k} - s_{i,t+k} \right\|_2^2 \right),
\label{eq:nmse}
\end{equation}
where $\hat{s}_{i,t+k}, s_{i,t+k} \in \mathbb{R}^8$ denote the predicted and recorded normalized physical states at rollout step $k$ for discharge $i$. 
The source model for subsequent cross-device adaptation is selected on the $114$ HL-3 validation discharges using a composite criterion that equally weights $\mathrm{NMSE}_{100}$ and $\mathrm{NMSE}_{500}$ ($H=100$ ms and $H=500$ ms horizons) to balance medium-term predictive accuracy and long-term rollout stability.
\subsubsection{Cross-device adaptation}
\label{sec:cross-device-adapation}
To investigate how learned representations and transition dynamics transfer across tokamaks with distinct geometries and actuator configurations, we evaluate a modular initialization framework when adapting the HL-3 source model to EXL-50U. The architecture is partitioned into three transferable modules: the shared actuator encoders (the token MLPs within $E_I$ and $E_U$), the temporal dynamics backbone (comprising the input projection $\phi_{\mathrm{in}}$, the three-layer GRU, and the output layer normalization $\phi_{\mathrm{out}}(\mathrm{LayerNorm})$, and the prediction heads ($f_s$ and $f_I$).

As summarized in Table~\ref{tab:transfer_strategies}, five initialization strategies are constructed to isolate the contribution of each module: 
\begin{itemize}
\item \texttt{Full} transfers all three pretrained modules.
\item \texttt{Reset} trains the entire architecture from scratch on the target device. 
\item \texttt{Encoder-only} retains the shared actuator encoders while reinitializing the dynamics backbone and prediction heads to learn target-specific state transitions atop the transferred latent space. 
\item \texttt{Encoder-reset} preserves the pretrained dynamics backbone and prediction heads while reinitializing the shared encoders (including the shared parameters of the EMA target encoder $\bar{E}_I$), testing whether the learned transition dynamics remain valid when decoupled from their original actuator manifold. 
\item \texttt{Heads-reset} retains both the shared encoders and dynamics backbone while reinitializing only the prediction heads to adapt the readout mappings. 
\end{itemize}
Because coil layouts and channel counts ($N_d$) are specific to each tokamak, the target-device embedding $e_d$, the device-specific output projections, and the coil-identity embeddings ($e_i^I, e_i^U$) are newly initialized across all five strategies using identical random seeds.
\begin{table}[t]
\centering
\caption{Modular parameter initialization strategies
for cross-device adaptation.}
\label{tab:transfer_strategies}
\setlength{\tabcolsep}{4pt}
\renewcommand{\arraystretch}{1.15}
\begin{tabular}{@{}lccccc@{}}
\hline
Modular strategies
& \texttt{Full}
& \texttt{Enc.-only}
& \texttt{Enc.-reset}
& \texttt{Heads-reset}
& \texttt{Reset} \\
\hline
Shared actuator encoders
& Inherited & Inherited & Reset & Inherited & Reset \\

Temporal dynamics backbone
& Inherited & Reset & Inherited & Inherited & Reset \\

Prediction heads
& Inherited & Reset & Inherited & Reset & Reset \\

\hline
\end{tabular}

\vspace{2pt}
\parbox{\linewidth}{\footnotesize
\texttt{Enc.-only}: encoder-only inheritance;
\texttt{Enc.-reset}: encoder-reset;
\texttt{Heads-reset}: heads-reset;
``Inherited'' denotes source-pretrained parameters,
``Reset'' denotes reinitialization.
}
\end{table}

\begin{figure}[t]
  \centering
  \includegraphics[width=\textwidth]{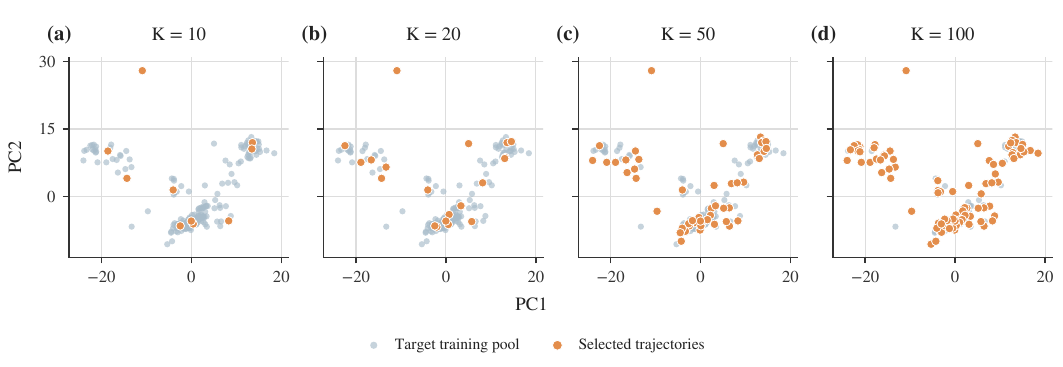}
  \vspace{-.5cm}
  \caption{\textbf{Principal component analysis (PCA) visualization of representative discharge selection across target-data budgets.} Gray points denote trajectories in the EXL-50U adaptation training pool, and orange points indicate the representative trajectories selected via k-means clustering for budgets of (a) $K = 10$, (b) $K = 20$, (c) $K = 50$, and (d) $K = 100$. All panels share an identical projection onto the first and second principal components (PC1 and PC2) of standardized trajectory-level statistical features with uniform axis limits.}
  \label{fig:fig3}
\end{figure}
The EXL-50U discharges are partitioned into a $207$-discharge training pool, a $29$-discharge validation set for checkpoint selection, and a strictly held-out $60$-discharge test set for final evaluation. Furthermore, to evaluate adaptation across different target-data budgets while avoiding arbitrary sampling variance, we select $K$ representative discharges from the EXL-50U training pool via k-means clustering. Each discharge in the training pool is summarized by a standardized statistical feature vector capturing the distributions and temporal variations of its physical states, coil currents, and control voltages, together with trajectory duration. Grouping these feature vectors into $K$ clusters with k-means++ initialization and selecting the discharge nearest to each centroid yields subsets that systematically cover the target operating space (Fig.~\ref{fig:fig3}). For each budget $K$, the identical $K$-discharge subset is used to adapt all five initialization strategies, while the validation and test sets remain strictly held out and fixed across all experiments.

All strategies are trained for $140$ epochs using the Adam optimizer under a unified learning-rate and teacher-forcing schedule, with a global learning-rate reduction applied over the final $50$ epochs. For strategies that inherit the pretrained shared actuator encoders (\texttt{Full}, \texttt{Encoder-only}, and \texttt{Heads-reset}), the shared encoders are frozen during the first $40$ epochs to allow newly initialized modules to warm up, and are then unfrozen for joint fine-tuning with a reduced encoder learning rate. Meanwhile, strategies with randomly initialized encoders (\texttt{Reset} and \texttt{Encoder-reset}) update all parameters jointly from the first epoch. The teacher-forcing probability is initialized at $0.5$ for the first five epochs and linearly decayed to $0.0$ by epoch $30$, after which training proceeds with pure autoregressive feedback. For strategies that inherit the pretrained shared encoders (\texttt{Full}, \texttt{Encoder-only}, and \texttt{Heads-reset}), an $L^2$-starting-point ($L^2$-SP) regularization penalty~\cite{li2018explicit} is added to the joint loss in Eq.~\eqref{eq:joint_loss} to prevent catastrophic drift from the source representation space:
\[
\mathcal{L}_{\mathrm{adapt}} = \mathcal{L}_t + \lambda_{\mathrm{sp}} \left\| \theta_{\mathrm{enc}} - \theta_{\mathrm{enc}}^{\mathrm{src}} \right\|_2^2, \quad \lambda_{\mathrm{sp}} = 10^{-5},
\]
where $\theta_{\mathrm{enc}}$ and $\theta_{\mathrm{enc}}^{\mathrm{src}}$ denote the current and source-pretrained parameters of the shared actuator encoders, respectively. 
For each configuration and data budget, five target-training seeds are evaluated, with checkpoints selected using the same composite $100$ and $500$ ms validation criterion defined in Section \ref{sec:source_training}.

\section{Results and discussion}
\label{sec:result}

\begin{table}[t]
\centering
\caption{Source-device multi-horizon prediction errors (equal-shot normalized MSE) comparing external baselines and internal ablations.}
\label{tab:hl3_ablation}
\setlength{\tabcolsep}{4pt}
\begin{tabular}{lcccccc}
\hline
\textbf{Model / Variant} & \textbf{Latent $z_t^I$} & \textbf{EMA} & \textbf{TF} & \textbf{20 ms} & \textbf{100 ms} & \textbf{500 ms} \\
\hline
\multicolumn{7}{l}{\textit{External baselines}} \\
LSTM + attention  & $\times$ & $\times$ & $\times$ & $\mathbf{0.0206\!\pm\!0.0039}$ & $0.2011\!\pm\!0.0207$ & $1.8260\!\pm\!0.2427$ \\
MLP-NARX & $\times$ & $\times$ & $\times$ & $0.0448\!\pm\!0.0030$ & $0.2294\!\pm\!0.0147$ & $1.8790\!\pm\!0.5988$ \\
TCN & $\times$ & $\times$ & $\times$ & $0.0484\!\pm\!0.0037$ & $0.2767\!\pm\!0.0430$ & $2.2335\!\pm\!0.4617$ \\
\hline
\multicolumn{7}{l}{\textit{Proposed architecture \& ablations}} \\
\texttt{Full} & $\checkmark$ & $\checkmark$ & $\checkmark$ & $0.0847\!\pm\!0.0075$ & $\mathbf{0.1996\!\pm\!0.0148}$ & $\mathbf{0.5423\!\pm\!0.0380}$ \\
w/o Curriculum TF & $\checkmark$ & $\checkmark$ & $\times$ & $0.1433\!\pm\!0.0301$ & $0.2454\!\pm\!0.0114$ & $0.5869\!\pm\!0.0263$ \\
w/o Current latent & $\times$ & --- & $\checkmark$ & $0.1777\!\pm\!0.0063$ & $0.2773\!\pm\!0.0058$ & $0.5864\!\pm\!0.0157$ \\
Online target only ($\tau=0$) & $\checkmark$ & $\times$ & $\checkmark$ & $0.0974\!\pm\!0.0127$ & $0.2148\!\pm\!0.0194$ & $0.5561\!\pm\!0.0374$ \\
\hline
\end{tabular}
\end{table}
\subsection{Predictive performance and ablation study on the source device}
\label{sec:source model result}
We first evaluate the multi-step predictive accuracy of the proposed explicit-latent architecture on the $114$-discharge HL-3 validation set, which is held out from source-model training and is also used for source checkpoint selection as described in Section~\ref{sec:source_training}. 
All multi-step predictive results follow the multi-start rollout protocol in Section~\ref{sec:source_training} and equal-shot normalized MSE metric $\mathrm{NMSE}_H$ in Eq.~\eqref{eq:nmse}. Table~\ref{tab:hl3_ablation} provides the related results across five random training seeds. To benchmark against established sequence-modeling paradigms without latent actuator compression, we compare our full architecture (\texttt{Full}) with three baselines without JEPA involved yet trained under identical data splits, $15$-step observation histories, and checkpoint-selection rules: a single-device multivariable recurrent model with temporal attention (\textit{LSTM + attention})~\cite{Wu2025}, a sliding-window feedforward nonlinear autoregressive exogenous model (\textit{MLP-NARX})~\cite{chen1990nonlinear}, and a causal dilated temporal convolutional network (\textit{TCN})~\cite{bai2018empirical}. All three external baselines jointly predict the eight plasma observables and $17$ coil currents directly in physical coordinates. To isolate the contribution of each internal design choice, we further evaluate three ablated variants: removing scheduled teacher forcing to train with pure autoregressive feedback from the outset (\textit{w/o Curriculum TF}), removing the coil-current latent branch $z_t^I$ along with its encoder, prediction head, and recursive feedback (\textit{w/o Current latent}), and replacing the EMA target encoder with a stop-gradient online current encoder ($\tau = 0$, \textit{Online target only}). Notably, because the external baselines operate directly in physical coordinates without the JEPA formulation, the coil-current latent branch and EMA target regularization are not applicable, and they are trained without scheduled teacher forcing.

Comparing \texttt{Full} against the three external baselines in Table~\ref{tab:hl3_ablation} reveals a pronounced horizon-dependent crossover. At the short $20$ ms horizon, direct regression in raw physical coordinates achieves lower immediate errors across all three external models because \texttt{Full} compresses $17$ coil channels into a $64$-dimensional latent bottleneck regularized toward long-horizon stability. However, by the $100$ ms horizon, \texttt{Full} already surpasses all three baselines, and at $500$ ms the gap becomes more apparent: closed-loop rollout in raw physical coordinates suffers severe error accumulation across all external baselines, whereas \texttt{Full} maintains bounded long-term predictions, reducing the $500$ ms MSE by $70.3\%$--$75.7\%$ while simultaneously enabling modular cross-device adaptation across heterogeneous coil configurations.

The ablations in Table~\ref{tab:hl3_ablation} further quantify the effectiveness of each component. Removing the coil-current latent branch (\textit{w/o Current latent}) produces the steepest short-to-medium-horizon degradation, confirming that tracking the internal magnetic actuator state $z_t^I$ is essential for resolving coupled plasma--coil dynamics under external voltage commands. Omitting scheduled teacher forcing (\textit{w/o Curriculum TF}) increases the 20 and 100 ms errors by $+69.2\%$ and $+23.0\%$, respectively, demonstrating that gradual curriculum exposure to ground-truth states stabilizes early autoregressive optimization. Replacing the EMA target with an online stop-gradient target (\textit{Online target only}, $\tau = 0$) yields a consistent error increase across all horizons ($+15.0\%$ at 20 ms), indicating that a slowly evolving target encoder regularizes joint physical--latent representation learning.

\begin{figure}[t]
  \centering
  \includegraphics[width=.75\textwidth]{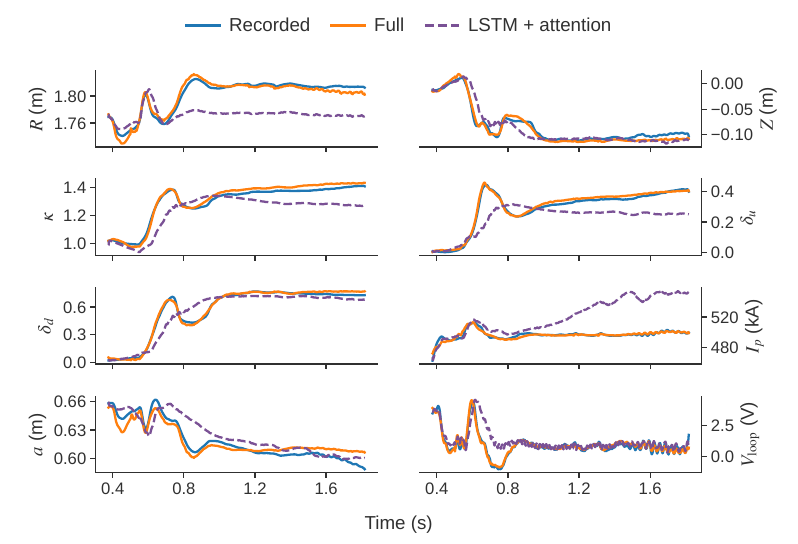}
  \vspace{-.5cm}
  \caption{\textbf{Autoregressive rollout on HL-3 validation discharge \#5909 comparing \texttt{Full} and the \textit{LSTM + attention} baseline.} Following a 15-step observation history initialization (0.361--0.376 s), the 1.441 s closed-loop rollout spans 0.376--1.817 s across all eight physical observables in their original physical units, comparing recorded measurements (solid blue), \texttt{Full} (solid orange), and \textit{LSTM + attention} (dashed purple).}
\label{fig:fig4}
\end{figure}
Fig.~\ref{fig:fig4} illustrates a $1.441$ s free-running rollout ($0.376$--$1.817$ s, initialized using the preceding 15 ms history over $0.361$--$0.376$ s) for HL-3 validation discharge \#5909, directly contrasting \texttt{Full} against the strongest external baseline (\textit{LSTM + attention}). Across nearly $1,500$ autoregressive steps, \texttt{Full} accurately tracks the coupled evolution of all eight physical observables, capturing the rapid transient excursion around $0.6$--$0.8$ s as well as the subsequent transition into the flat-top regime; aside from minor amplitude discrepancies during sharp local spikes in $I_p$ and $V_{\mathrm{loop}}$ and a slight late-stage drift in $R$ and $Z$, its trajectories remain tightly bounded and physically consistent throughout the entire window. In contrast, \textit{LSTM + attention} tracks the initial steps closely but lags and overly smooths the $0.6$--$0.8$ s transients across shaping channels ($\kappa$, $\delta_u$, $\delta_d$) and $V_{\mathrm{loop}}$, subsequently accumulating severe long-horizon drift during the flat-top—failing to follow the radial shift in $R$, decaying in $\kappa$ and $\delta_u$, and diverging upward in $I_p$ by over $50$ kA. These trajectory-level behaviors visually corroborate the quantitative $500$ ms error gap reported in table~\ref{tab:hl3_ablation}.

\subsection{Cross-device modular transfer mechanisms and physical attribution}
\begin{figure}[t]
\centering
\includegraphics[width=\textwidth]{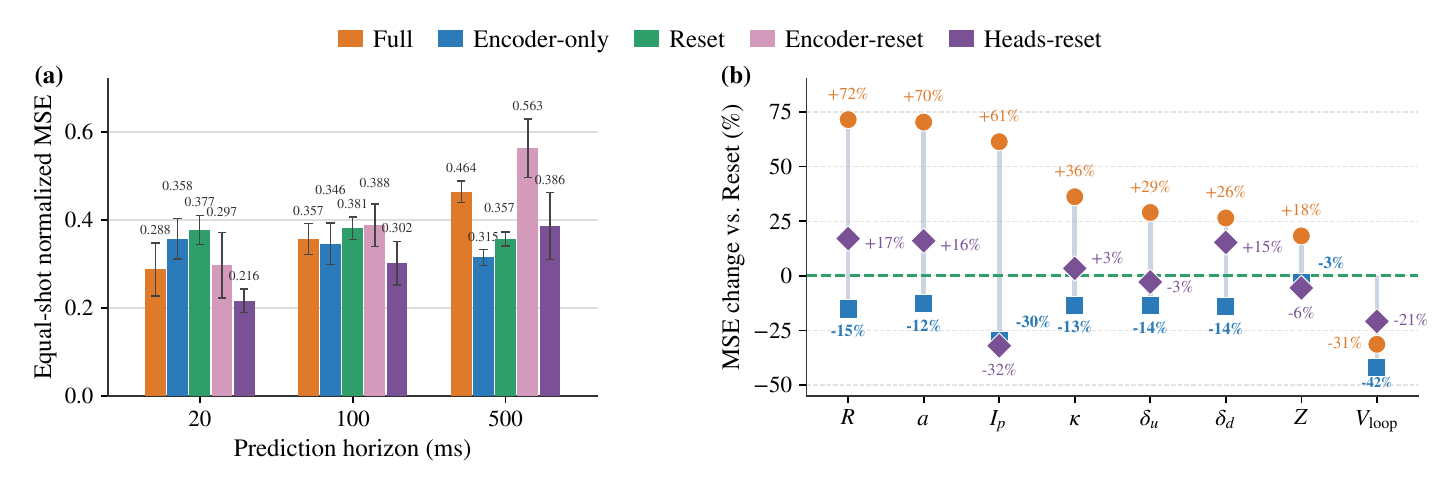}
\vspace{-.75cm}
\caption{\textbf{Cross-device modular transfer analysis on EXL-50U ($K = 50$, mean $\pm$ SD across five seeds).} (a) Multi-horizon equal-shot normalized MSE across five parameter-inheritance strategies at $20$, $100$, and $500$ ms. (b) Per-channel relative change in $500$ ms normalized MSE relative to the \texttt{Reset} baseline ($0\%$) across all eight physical observables, ordered by the negative-transfer severity of \texttt{Full}.}
\label{fig:sec32_transfer}
\end{figure}

To identify which architectural components encode device-invariant physical structure and which introduce cross-device dynamical bias, we evaluate five parameter-inheritance strategies, discussed in Section \ref{sec:cross-device-adapation}, on the held-out EXL-50U test set under a fixed target budget of $K = 50$ discharges across five random seeds. Fig.~\ref{fig:sec32_transfer} provides the evaluation comparison. 
\begin{figure}[t]
  \centering
  \includegraphics[width=.75\textwidth]{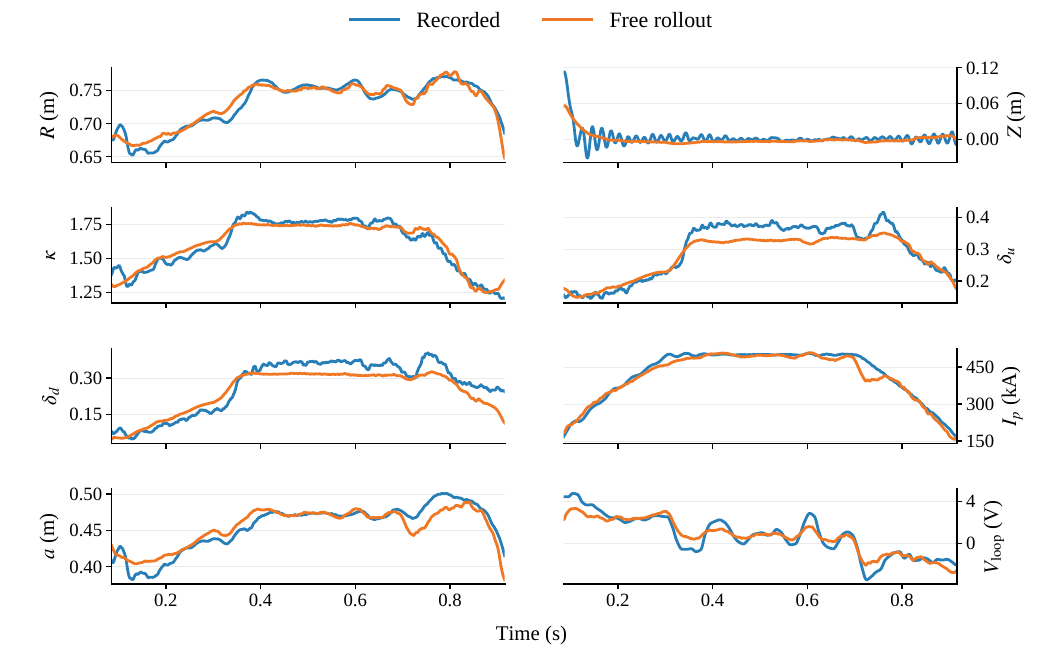}
  \vspace{-.5cm}\caption{\textbf{Autoregressive rollout on EXL-50U discharge \#17545 using \texttt{Encoder-only} ($K = 50$).} Following a 15-step observation history initialization, the $830$ ms closed-loop rollout spans the ramp-up, flat-top, and ramp-down phases across all eight physical observables, plotted in their original physical units.}
  \label{fig:fig6c}
\end{figure}

\begin{figure}[t]
    \centering    \includegraphics[width=\textwidth]{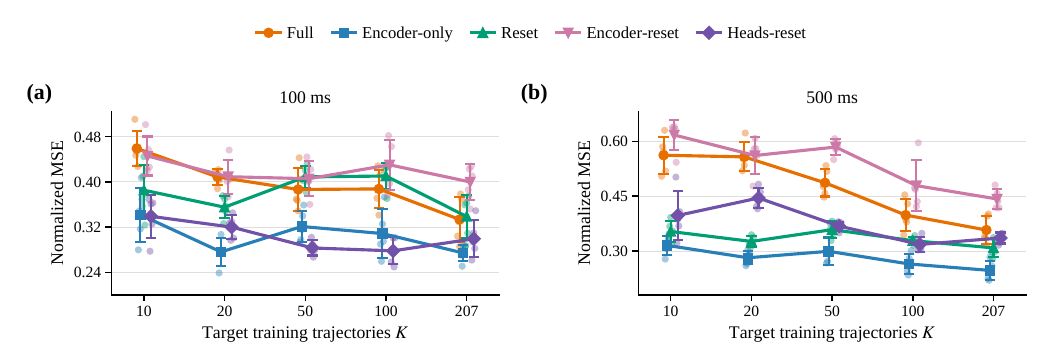}
    \vspace{-.75cm}
    \caption{\textbf{Target-device data efficiency on EXL-50U (mean $\pm$ SD across five seeds).} Equal-shot normalized MSE across five parameter-inheritance strategies as a function of the target training budget $K \in \{10, 20, 50, 100, 207\}$ at the (a) 100 ms and (b) 500 ms horizons, with translucent points denoting individual seeds.}
    \label{fig:fig7}
\end{figure}
Fig.~\ref{fig:sec32_transfer}(a) reveals a fundamental horizon-dependent reversal in transfer efficacy. At the short 20 ms horizon, retaining the pretrained recurrent dynamics core (\texttt{Heads-reset} and \texttt{Full}) yields the lowest prediction errors, whereas reinitializing the recurrent backbone (\texttt{Encoder-only} and \texttt{Reset}) incurs higher initial errors. Over such brief intervals, plasma evolution is dominated by local inertial continuity and smooth short-term trends, allowing a pretrained recurrent core to provide an effective dynamical warm start. However, as the free-running rollout extends to $100$ ms and $500$ ms, this short-term advantage reverses into severe negative transfer. Both \texttt{Full} and \texttt{Encoder-reset} deteriorate markedly beyond the \texttt{Reset} baseline at $500$ ms, and \texttt{Heads-reset} likewise loses its early advantage. The pronounced failure of \texttt{Encoder-reset} indicates that pairing freshly initialized encoders with a pretrained dynamics core induces an acute representation--dynamics mismatch. Conversely, \texttt{Encoder-only} is the only strategy that achieves strict positive transfer at $500$ ms while maintaining the tightest cross-seed variance. This confirms that cross-device transferability is governed by a clear functional separation: the shared encoders capture generalizable mappings from heterogeneous coil geometries and plasma states into a structured latent space, whereas the recurrent core inevitably internalizes source-device equilibrium dynamics that compound into drift during extended closed-loop rollouts on a different tokamak.

The per-channel decomposition at 500 ms in Fig.~\ref{fig:sec32_transfer}(b) clarifies the physical origin of this divergence. The negative transfer of \texttt{Full} is not uniform across observables; rather, it is heavily concentrated in global radial balance ($R$), plasma current evolution ($I_p$), and boundary shaping geometry ($a$, $\kappa$, $\delta_{\mathrm{u}}$, and $\delta_{\mathrm{d}}$). Physically, transferring from a conventional tokamak (HL-3) to a spherical tokamak (EXL-50U) alters the aspect ratio, magnetic field curvature, and passive-structure eddy-current time constants that govern long-term equilibrium evolution in these channels. Notably, \texttt{Full} still improves over \texttt{Reset} on $V_{\mathrm{loop}}$, reflecting that direct inductive coupling between coil voltage excitation and loop voltage is more consistent across devices than long-horizon shape equilibrium. Resetting only the output heads (\texttt{Heads-reset}) partially mitigates output-scaling mismatch—recovering performance in $I_p$ and $Z$—but leaves the underlying recurrent state transitions biased toward the source device, resulting in persistent degradation across the shaping channels. By reinitializing the recurrent dynamics core while preserving the pretrained encoders, \texttt{Encoder-only} eliminates this dynamical mismatch entirely, delivering consistent positive transfer across all eight physical observables, with the largest relative gains in the electromagnetic channels ($V_{\mathrm{loop}}$ and $I_p$) and uniform error reductions across every geometric and positional variable. In addition, our empirical studies also show that these transfer gains are insensitive to the specific encoder freezing schedule at $K = 50$: keeping the shared encoders permanently frozen ($0.305 \pm 0.036$ at $500$ ms), fine-tuning them jointly from the first epoch ($0.307 \pm 0.036$), and applying the default two-stage unfreezing schedule ($0.299 \pm 0.038$) all yield comparable long-horizon accuracy well within cross-seed variance. Notably, the fact that completely frozen encoders nearly match staged fine-tuning implies that the pretrained actuator representations are directly reusable across tokamaks.

To illustrate how these aggregate statistical gains translate into closed-loop physical fidelity, Fig.~\ref{fig:fig6c} presents an $830$ ms autoregressive rollout on a representative held-out EXL-50U test discharge (\#17545) generated by the \texttt{Encoder-only} model adapted with $K = 50$ target discharges. Spanning the complete current ramp-up, the $\sim 500\text{ kA}$ flat-top, and the subsequent ramp-down phases, the transferred world model accurately reproduces the coupled evolution of all eight physical observables in their original physical units. In particular, the trajectories remain tightly bounded without long-horizon drift across both the electromagnetic channels ($I_p$ and $V_{\mathrm{loop}}$) and the plasma boundary shaping parameters ($R$, $Z$, $a$, $\kappa$, $\delta_{\mathrm{u}}$, and $\delta_{\mathrm{d}}$), demonstrating that combining pretrained cross-device encoders with a target-adapted recurrent core captures full-discharge spherical-tokamak dynamics from a modest target dataset.

\subsection{Target-device data efficiency, sampling robustness, and physical-unit accuracy}

\begin{figure}[t]
    \centering     \includegraphics[width=.875\textwidth]{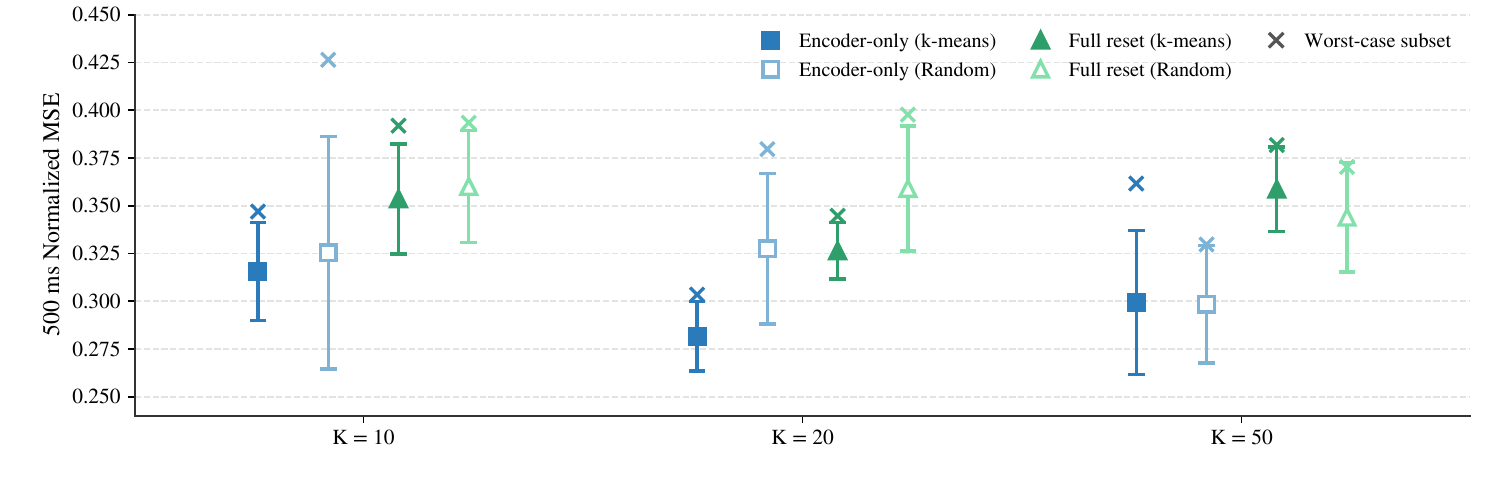}
      \vspace{-.5cm}
    \caption{\textbf{Subset-sampling robustness on EXL-50U at the 500 ms horizon (mean $\pm$ SD across five seeds).} Comparison of representative $k$-means++ sampling (filled markers) against uniform random sampling (open markers) for \textit{Encoder-only} and \textit{Reset} in the low-to-moderate data regime ($K \in \{10, 20, 50\}$), with crosses indicating the worst-case subset error.}
    \label{fig:fig8}
\end{figure}

To assess how modular transfer scales with target-device data availability—a central constraint during the early commissioning of a new tokamak—we evaluate all five parameter-inheritance strategies across target training budgets $K \in \{10, 20, 50, 100, 207\}$ on the held-out EXL-50U test set (Fig.~\ref{fig:fig7}(a), (b)). Across the entire budget range, \texttt{Encoder-only} delivers the strongest long-horizon performance and substantial sample-efficiency gains. At the 500 ms horizon, \texttt{Encoder-only} already matches the accuracy of training from scratch on the full 207-discharge pool (\texttt{Reset}) using only $K = 10$ target discharges, and decisively outperforms full-pool \texttt{Reset} from $K = 20$ onward—representing an order-of-magnitude reduction in target-device data requirements. Notably, this advantage does not vanish as data becomes abundant: even at $K = 207$, \texttt{Encoder-only} maintains a clear asymptotic margin over \texttt{Reset}, indicating that the pretrained cross-device encoders provide an enduring structural inductive bias rather than merely a low-data warm start. At 100 ms, \texttt{Heads-reset} and \texttt{Encoder-only} share the lowest error envelope across budgets, whereas \texttt{Full} and \texttt{Encoder-reset} remain persistently degraded at 500 ms even when the full target pool is available, confirming that inherited source-device dynamical biases are difficult to eliminate through fine-tuning alone.

Because early experimental campaigns often offer limited control over which discharges are available, Fig.~\ref{fig:fig8} evaluates the sensitivity of 500 ms performance to subset selection by comparing representative $k$-means++ sampling against uniform random sampling. We focus on the low-to-moderate data regime ($K \in \{10, 20, 50\}$) where subset composition matters most, as both strategies converge by $K = 50$ and become identical at the full pool ($K = 207$). Two conclusions emerge. It can be observed that regardless of the sampling protocol, \texttt{Encoder-only} consistently outperforms \texttt{Reset} under both $k$-means++ and random sampling across all tested budgets. Meanwhile, consistent with our intuition, in the data-scarce regime ($K = 10$ and $K = 20$), representative $k$-means++ sampling substantially reduces cross-seed variance. 
\begin{table}[t]
\centering
\caption{Physical-unit RMSE at the 500 ms horizon on the EXL-50U test set (mean $\pm$ SD across five seeds).}
\label{tab:sec33_phys_rmse}
\scriptsize
\setlength{\tabcolsep}{4.5pt}
\begin{tabular}{llccccc}
\hline
 & & \multicolumn{2}{c}{\textbf{$K = 50$}} & \multicolumn{2}{c}{\textbf{$K = 207$ (Full pool)}} & \textbf{Gain} \\
\cline{3-4} \cline{5-6}
\textbf{Channel} & \textbf{Unit} & \textbf{Reset} & \textbf{Encoder-only} & \textbf{Reset} & \textbf{Encoder-only} & \textbf{($K=207$)} \\
\hline
$I_p$ & kA & $39.7\!\pm\!1.6$ & $\mathbf{33.1\!\pm\!3.5}$ & $29.5\!\pm\!2.0$ & $\mathbf{25.0\!\pm\!1.8}$ & $-15.2\%$ \\
$R$ & mm & $22.9\!\pm\!1.1$ & $\mathbf{21.0\!\pm\!1.5}$ & $22.0\!\pm\!1.5$ & $\mathbf{20.4\!\pm\!1.2}$ & $-7.4\%$ \\
$Z$ & mm & $11.9\!\pm\!0.3$ & $\mathbf{11.7\!\pm\!0.4}$ & $11.6\!\pm\!0.5$ & $\mathbf{11.4\!\pm\!0.2}$ & $-2.0\%$ \\
$a$ & mm & $19.0\!\pm\!0.6$ & $\mathbf{17.7\!\pm\!0.7}$ & $17.6\!\pm\!1.0$ & $\mathbf{16.5\!\pm\!1.1}$ & $-5.9\%$ \\
$\kappa$ & --- & $0.107\!\pm\!0.002$ & $\mathbf{0.099\!\pm\!0.006}$ & $0.099\!\pm\!0.005$ & $\mathbf{0.083\!\pm\!0.011}$ & $-15.5\%$ \\
$\delta_{\mathrm{u}}$ & --- & $0.048\!\pm\!0.002$ & $\mathbf{0.045\!\pm\!0.002}$ & $0.046\!\pm\!0.002$ & $\mathbf{0.042\!\pm\!0.002}$ & $-8.5\%$ \\
$\delta_{\mathrm{d}}$ & --- & $0.064\!\pm\!0.002$ & $\mathbf{0.059\!\pm\!0.003}$ & $0.061\!\pm\!0.002$ & $\mathbf{0.054\!\pm\!0.003}$ & $-11.1\%$ \\
$V_{\mathrm{loop}}$ & V & $1.03\!\pm\!0.11$ & $\mathbf{0.78\!\pm\!0.13}$ & $0.87\!\pm\!0.05$ & $\mathbf{0.61\!\pm\!0.04}$ & $-30.7\%$ \\
\hline
\end{tabular}
\end{table}

Finally, Table~\ref{tab:sec33_phys_rmse} translates these normalized gains into physical-unit RMSE at the 500 ms horizon for \texttt{Encoder-only} and \texttt{Reset} under both limited ($K = 50$) and full-pool ($K = 207$) budgets. \texttt{Encoder-only} achieves lower physical error across all eight plasma observables under both budgets. At $K = 207$, the largest relative reductions occur in the electromagnetic channels ($V_{\mathrm{loop}}$ and $I_p$) and plasma elongation ($\kappa$), accompanied by consistent improvements across triangularity ($\delta_{\mathrm{u}}$, $\delta_{\mathrm{d}}$) and millimeter-scale positional and radial accuracy ($R$, $Z$, and $a$). Equally notable from a practical standpoint, \texttt{Encoder-only} adapted with just $K = 50$ discharges already matches or surpasses full-pool \texttt{Reset} ($K = 207$) across several key equilibrium channels, confirming that cross-device encoder transfer yields engineering-grade long-horizon physical fidelity at a fraction of the experimental cost.

\subsection{Demonstration of model-based trajectory planning on the target device}
Beyond passive trajectory prediction, a control-oriented world model must capture the causal sensitivity of plasma equilibrium states to multi-channel magnetic actuation. To demonstrate this capability on EXL-50U, we evaluate a $200$ ms inward radial position regulation task on a representative flat-top test discharge (\#15504, initialized at $t_0 = 312.5$ ms with a target displacement of $\Delta R^* = -9.365$ mm) using a receding-horizon MPC framework built around an ensemble of $M = 5$ independently adapted \texttt{Encoder-only} ($K = 50$) models. To prevent out-of-distribution (OOD) surrogate exploitation during continuous voltage optimization, action selection proceeds in three stages at each decision step. First, conditioned on the preceding $15$ ms observation history, the controller retrieves a finite pool of realistic multi-channel voltage sequences from the 207-discharge training library (excluding the test discharge) alongside a constant-voltage hold baseline. Second, each candidate sequence is rolled out autoregressively across the frozen model ensemble and filtered against hardware voltage limits, physical state-envelope bounds, and an epistemic-uncertainty gate. Third, the admissible candidate minimizing ensemble-mean radial tracking error is selected and executed in a receding-horizon manner. To verify physical consistency beyond the neural surrogate, the resulting $200$ ms voltage trajectory is replayed open-loop in the nonlinear free-boundary equilibrium solver MEQ/FGE~\cite{Heiss2026FGE,Ding2026EXL50UFGE}. The full mathematical formulation, retrieval criteria, and solver replay settings are detailed in Appendix~\ref{app:mpc}.
\begin{figure}[!t]
  \centering  \includegraphics[width=.9\textwidth]{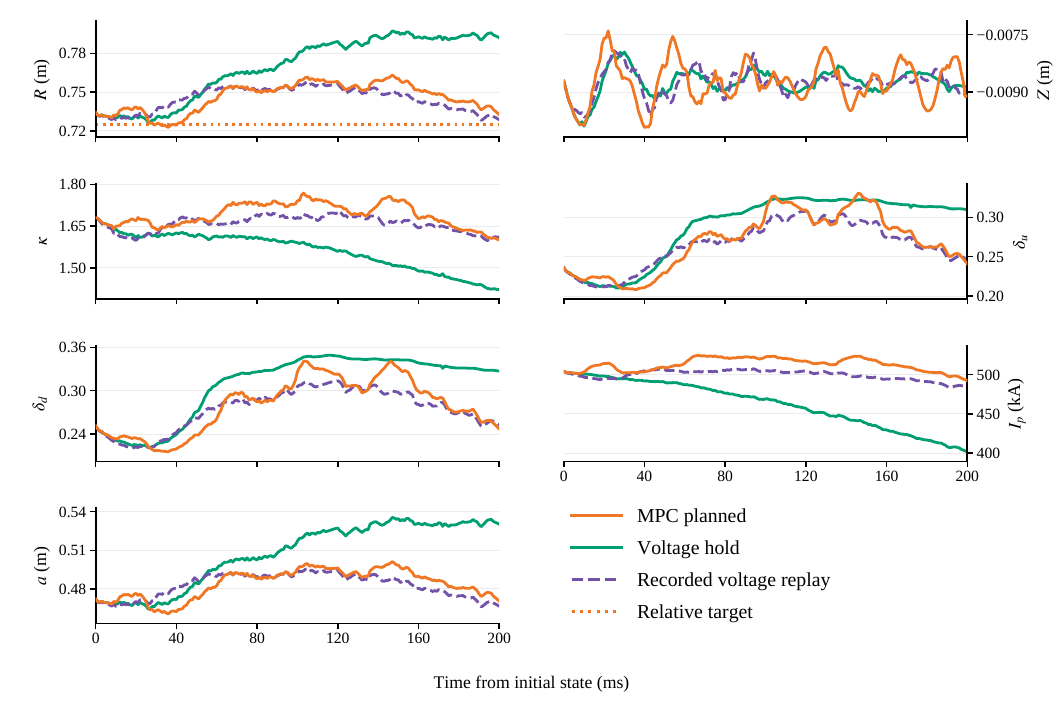}
  \vspace{-.5cm}
  \caption{\textbf{Physics-solver verification of model-based trajectory planning on EXL-50U discharge \#15504 over a $200$ ms flat-top window ($t_0 = 312.5\text{ ms}$).} Seven physical observables simulated via open-loop action replay in the nonlinear free-boundary equilibrium solver MEQ/FGE (with an active vertical-stabilization PID loop) are compared: \textit{MPC planned} (solid orange, synthesized by the five-member \texttt{Encoder-only}, $K = 50$ ensemble for $\Delta R^* = -9.365\text{ mm}$), \textit{Voltage hold} (solid green, constant initial voltages), \textit{Recorded voltage replay} (dashed purple, actual experimental voltage commands), and the \textit{Relative target} reference (dotted orange, anchored to the MEQ initial state).}
\label{fig:fig9}

\end{figure}

Within the world-model ensemble, holding the initial coil voltages constant (\textit{Voltage hold}) causes continuous drift away from the target, whereas the receding-horizon controller reaches the target vicinity within 25 ms and maintains a stable plateau across the 200 ms window. Fig.~\ref{fig:fig9} presents the corresponding $200$ ms open-loop replay in MEQ/FGE across seven physical observables ($V_{\mathrm{loop}}$ is omitted as it is not directly output by MEQ), with the target displacement $\Delta R^* = -9.365$ mm anchored to the MEQ initial state (\textit{Relative target}, $R \approx 0.725$ m). Under \textit{Voltage hold}, uncompensated inductive flux consumption causes $I_p$ decaying by nearly $100$ kA (from $503$ to $402$ kA), accompanied by a severe outward radial drift of nearly $+60$ mm ($R$ reaching 0.793 m), progressive expansion in $a$, and a collapse in $\kappa$ from $1.66$ to $1.43$. In contrast, the open-loop replay of the MPC-planned voltages (\textit{MPC planned}) closely reproduces the multi-state evolution of replaying the recorded experimental voltages (\textit{Recorded voltage replay}), driving $R$ inward to reach the target reference at $t = 25$--$35$ ms, tracking the intermediate profile within a few millimeters, and converging back to the target at $t = 200$ ms without incurring the outward drift.
\begin{figure}[t]
    \centering
    \includegraphics[width=.75\textwidth]{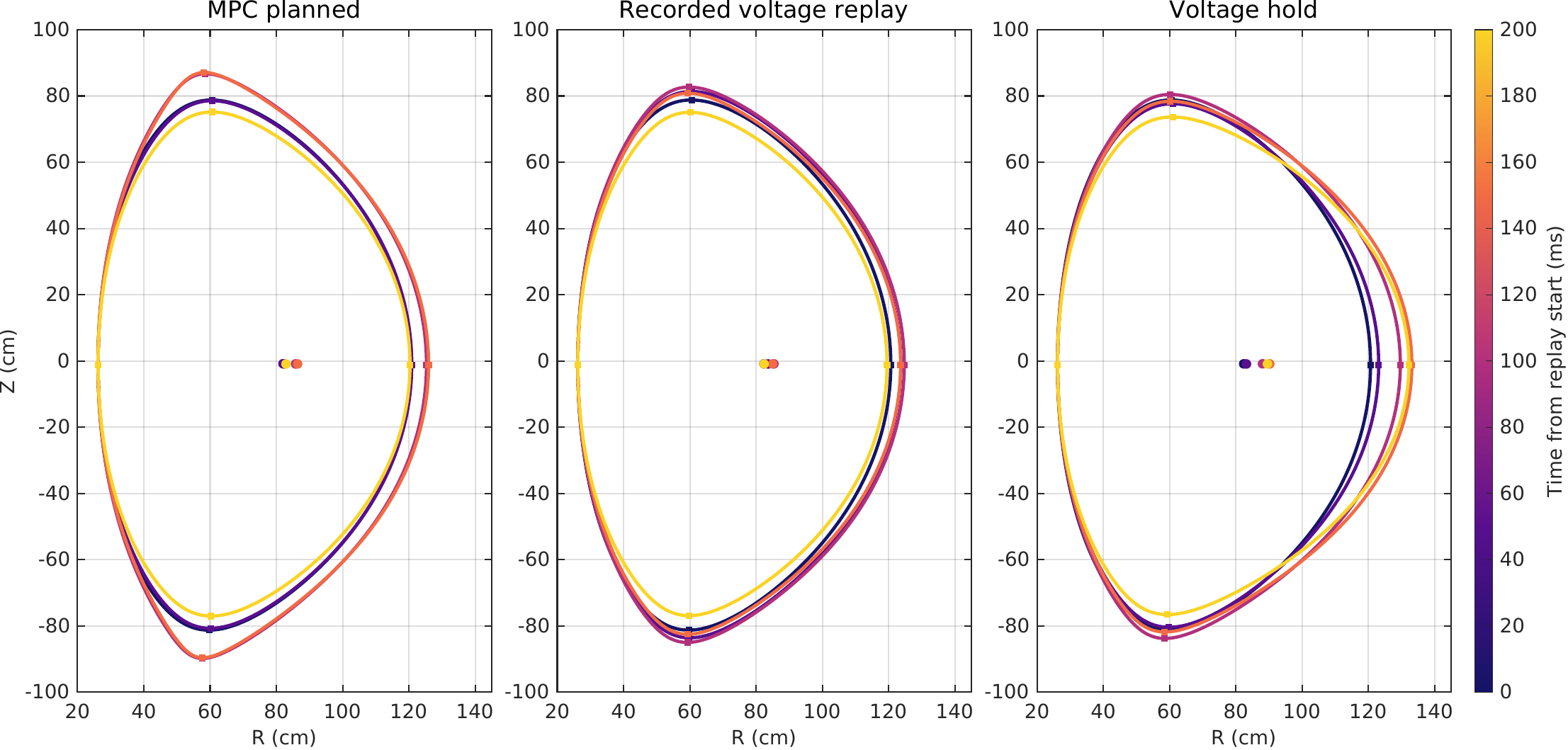}
    \caption{\textbf{Evolution of the last closed flux surface (LCFS) in the poloidal $(R, Z)$ plane during the $200$ ms MEQ/FGE open-loop replay on EXL-50U discharge \#15504.} Snapshots are color-coded by elapsed time from replay start ($0$--$200$ ms), with central markers denoting the plasma center and boundary markers indicating radial and vertical extrema. Comparing \textit{MPC planned} (left), \textit{Recorded voltage replay} (middle), and \textit{Voltage hold} (right) visually confirms that the MPC-planned voltages prevent the severe outward radial expansion and vertical flattening seen under \textit{Voltage hold}, preserving a well-confined D-shaped boundary closely matching the recorded replay.}
    \label{fig:lcfs}
\end{figure}

Crucially, although the planning objective penalizes only radial position error, constraining candidate retrieval and state envelopes within the learned world model preserves global equilibrium quality across all coupled observables, as visualized in the poloidal last closed flux surface (LCFS) evolution in Fig.~\ref{fig:lcfs}. It can be observed that whereas \textit{Voltage hold} suffers progressive outward radial expansion accompanied by vertical flattening, \textit{MPC planned} generally maintains a well-confined D-shaped cross-section that converges tightly back to the initial boundary geometry at $t = 200$ ms, closely mirroring \textit{Recorded voltage replay}. Furthermore, throughout the $200$ ms MEQ/FGE replay, the MPC sequence sustains the $500$ kA current flat-top, maintains plasma elongation ($\kappa \approx 1.62$--$1.76$) and minor radius ($a \approx 0.47$--$0.50$ m), and tracks the temporal evolution of both triangularities ($\delta_u$ and $\delta_d$), while $Z$ remains tightly stabilized around $-0.01$ m by the active vertical-stabilization PID loop. These cross-simulator results demonstrate that the transferred world model captures physically valid multi-actuator couplings on EXL-50U, enabling effective trajectory planning from limited target-device data without accessing future experimental measurements of the test discharge.
\section{Conclusion and Future Directions}
In this study, we have developed a modular explicit-latent predictive architecture to address the challenge of transferring control-oriented plasma dynamics models across tokamaks with distinct geometries and magnetic actuator configurations. By retaining eight core plasma equilibrium and shaping observables in explicit physical coordinates while mapping variable-channel coil currents and control voltages into fixed-dimensional latent spaces via token-based encoders, the proposed JEPA architecture supports direct physical trajectory supervision alongside closed-loop autoregressive rollout without requiring high-dimensional actuator signal reconstruction. 
Systematic evaluations from the conventional tokamak HL-3 (17 actuator channels) to the spherical tokamak EXL-50U (11 actuator channels) show that
\texttt{Encoder-only} adapted with just $K = 10$ representative discharges matches the $500$ ms accuracy of training from scratch on the full $207$-discharge pool and outperforms it from $K = 20$ onward, with $k$-means++ subset selection further halving cross-seed variance and suppressing worst-case errors in the data-scarce regime. Furthermore, integrating an ensemble of adapted \texttt{Encoder-only} models into an uncertainty-aware, retrieval-based MPC framework enables effective radial position regulation on EXL-50U, with $200$ ms open-loop replay in the nonlinear free-boundary solver MEQ/FGE confirming concurrent preservation of the $500$ kA plasma current flat-top and global shaping equilibrium.

In the future, extending the proposed framework to multi-device pretraining across broader plasma current flat-tops, ramp-up/ramp-down transients, and diverse divertor configurations will be meaningful for approaching zero- or few-shot generalization on newly commissioned tokamaks. Besides, augmenting the eight macroscopic magnetic observables with internal profile indicators (such as poloidal beta $\beta_p$ and internal inductance $l_i$), alongside advancing the downstream controller from open-loop solver replay to closed-loop receding-horizon feedback with continuous action refinement, will further strengthen the applicability of transferable world models for integrated tokamak control.

\ack{This work was supported in part by the National Key Research and Development Program of China under Grant 2024YFE03020001.}
\data{The implementation of the proposed model is available from the corresponding author upon reasonable request. The experimental discharge data from HL-3 and EXL-50U, as well as the MEQ simulation code used in this study, are not publicly available as they remain the property of their respective owners and are subject to institutional access restrictions. Access to these data and code must therefore be requested independently from their respective owners.}
\appendix
\section{Retrieval-based receding-horizon MPC formulation}
\label{app:mpc}

This appendix details the retrieval-based, uncertainty-aware model predictive control (MPC) framework and physics-solver verification protocol summarized in Section~3.4.

\subsection{Task setup and world-model ensemble}
We evaluate a 200 ms inward radial position regulation task on a representative EXL-50U flat-top validation discharge (\#15504), initialized at $t_0 = 312.5$ ms using the preceding 15 ms observation history. The control objective is to drive the plasma geometric center inward by a relative displacement of $\Delta R^* = -9.365$ mm from its initial radial position while preserving global equilibrium stability. To quantify predictive uncertainty and mitigate single-model bias, the planner operates over an ensemble of $M = 5$ independently trained \texttt{Encoder-only} ($K = 50$) checkpoints, all kept frozen throughout trajectory optimization.

\subsection{Context-conditioned candidate retrieval}
Direct continuous gradient optimization over neural world models frequently exploits OOD action regions where surrogate predictions might become unreliable. To prevent such surrogate exploitation, each decision step constructs a finite pool of up to $21$ physically realistic, $20$-step ($H = 20$ ms), 11-channel ($C = 11$, CS and PS1--PS10) voltage sequences from the $207$-discharge EXL-50U training library (strictly excluding the test discharge) before world-model rollout:

\begin{enumerate}
    \item \textit{Context ranking and actuation pre-filtering:} Using a standardized history feature vector of the preceding $15$-step history of physical states, coil voltages, and their one-step increments, all library segments are ranked by context distance, excluding segments exceeding a distance threshold. Each remaining segment is bridged to the current command $U_{t-1}$ via a two-step linear transition for smooth actuation switching and pre-filtered against channel-wise hardware voltage amplitude limits ($[u_c^{\min}, u_c^{\max}]$) and slew-rate constraints. The top $12$ closest passing candidates are retained to anchor the pool to locally valid operating regimes.
    \item \textit{Greedy farthest-point diversity selection:} From the remaining passing candidates (starting from the 13th), up to 8 additional segments are selected iteratively to prevent action collapse and broaden actuation coverage. Letting $\mathcal{A}$ denote the anchor set initialized solely with the single closest neighbor ($U_{\mathrm{near}}^{(1)}$), each iteration selects the remaining candidate maximizing the minimum distance to $\mathcal{A}$ and appends it to $\mathcal{A}$, repeating until 8 segments are chosen or candidates are exhausted. Dissimilarity between two voltage plans $A$ and $B$ is measured by the channel-normalized root-mean-square distance:
    \begin{equation}
        d(A, B) = \sqrt{\frac{1}{H C} \sum_{k=1}^{H} \sum_{c=1}^{C} \left(\frac{A_{k,c} - B_{k,c}}{u_c^{\max} - u_c^{\min}}\right)^2}.
    \end{equation}
\end{enumerate}

Finally, a constant-voltage hold baseline ($U_{t+k} \equiv U_{t-1}$) is appended to the pool as a conservative reference, eventually yielding the $21$ candidate commands.

\subsection{Admissibility filtering and objective ranking}
Each candidate sequence $U$ in the constructed pool is rolled out autoregressively over $H = 20$ ms across all $M = 5$ ensemble members from their respective recurrent hidden states. Because hardware voltage amplitude and slew-rate limits are already enforced during candidate construction, rollout admissibility verifies three additional criteria to safeguard against numerical instability and OOD excursions:
\begin{enumerate}
    \item \textit{Numerical validity:} Multi-step predictions remain finite across all ensemble members and rollout steps.
    \item \textit{State-envelope confinement:} Predicted trajectories for $\kappa$, $\delta_u$, $\delta_d$, $a$, $I_p$, and $V_{\mathrm{loop}}$ remain within the 0.5th--99.5th percentiles of the EXL-50U training distribution.
    \item \textit{Epistemic-uncertainty gate:} The ensemble standard deviation across radial and vertical positions ($R$ and $Z$) does not exceed $1.05\times$ that of the constant-voltage hold baseline.
\end{enumerate}

Admissible candidates are ranked by the ensemble-mean normalized radial tracking objective:
\begin{equation}
    \mathcal{J}(U) = \frac{1}{M H'} \sum_{m=1}^{M} \sum_{k=1}^{H'} \left(\hat{R}_{t+k}^{(m)}(U) - R^*\right)^2, \quad H' \le 20,
\end{equation}
where $\hat{R}_{t+k}^{(m)}(U)$ denotes the radial position predicted by ensemble member $m$ at step $t+k$, and $R^*$ is the normalized target radial position corresponding to $\Delta R^*$. As a safety fallback, if fewer than two non-hold candidates satisfy all four admissibility criteria, the controller defaults to the constant-voltage hold baseline.

\subsection{Receding-horizon execution and MEQ/FGE verification}
Following standard receding-horizon control, only the first $7$ ms of the highest-ranked voltage sequence are committed at each decision step. The recurrent hidden states of all five ensemble members are then advanced over this $7$ ms window, and the ensemble-mean state prediction updates the $15$-step observation history for the next retrieval cycle. Repeating this closed-loop planning procedure yields a complete $200$ ms multi-channel voltage trajectory.

To verify physical consistency independently of the neural surrogate, the planned $200$ ms voltage trajectory is replayed open-loop in the nonlinear free-boundary equilibrium solver MEQ/FGE. The solver is initialized at $t_0 = 312.5$ ms using channel-wise affine power-supply mappings calibrated to EXL-50U, with an active vertical-stabilization PID loop enabled to maintain vertical stability during the open-loop replay.
\clearpage
\section{Key Parameter Settings}
\begin{table}[htbp]
\centering
\caption{Summary of key parameter settings used throughout this study.}
\label{tab:hyperparams}
\footnotesize
\begin{tabular}{@{}lll@{}}
\toprule
\textbf{Parameter} & \textbf{Value} \\
\midrule
\multicolumn{2}{@{}l}{\textit{Device geometry \& data normalization}} \\
Sampling interval ($\Delta t$) & $1$ ms \\
Device major radius ($R_0$) & $1.78$ m (HL-3) / $0.925$ m (EXL-50U) \\
Limiter minor radius ($a_{\mathrm{wall}}$) & $0.6925$ m (HL-3) / $0.546$ m (EXL-50U) \\
Actuator channels ($N_d$) & $17$ (HL-3: CS + $16$ PF) / $11$ (EXL-50U: CS + $10$ PS) \\
Physical state baseline ($b_j$) & $10$th percentile of training samples \\
\midrule
\multicolumn{2}{@{}l}{\textit{Explicit-latent model architecture}} \\
Observation history window ($L$) & $15$ steps ($15$ ms) \\
Explicit physical state dimension ($s_t$) & $8$ \\
Per-coil token input / hidden dimension & $11 \to 32$ (Linear--LayerNorm--Mish) \\
Coil-identity / device embedding dim ($e_i, e_d$) & $2$ / $4$ \\
Device-specific output projection & $32N_d \to 64 \to 64$ ($544$ / $352 \to 64 \to 64$) \\
Current \& action latent dimension ($z_t^I, a_t$) & $64$ each (structured state $z_t \in \mathbb{R}^{72}$) \\
Dynamics input projection ($\phi_{\mathrm{in}}$) & $140 \to 384$ (Linear--LayerNorm--Mish) \\
Recurrent backbone (GRU) & $3$ layers, hidden dimension $384$ \\
Prediction heads ($f_s, f_I$) & Shared $384 \to 256$; readouts $256 \to 8$ / $64$ \\
\midrule
\multicolumn{2}{@{}l}{\textit{Source pretraining (HL-3)}} \\
Train / validation split & $1,022$ / $114$ discharges ($9:1$) \\
Trajectory chunk length / max batch size & Up to $512$ steps / $128$ chunks \\
Optimizer / precision & Adam (weight decay $0$) / BF16 \\
Total epochs / gradient norm clipping & $140$ / $1.0$ \\
Learning rate schedule & Linear warmup ($3$ ep) to $5\times 10^{-4}$; cosine to $5\times 10^{-5}$ \\
EMA decay ($\tau$) / latent loss weight ($\lambda_I$) & $0.99$ / $0.1$ \\
Scheduled teacher forcing & Linear decay $1.0 \to 0.0$ (epochs $1$--$50$) \\
\midrule
\multicolumn{2}{@{}l}{\textit{Cross-device adaptation (EXL-50U)}} \\
Train / validation / test split & $207$ / $29$ / $60$ discharges \\
Target data budgets ($K$) / random seeds & $\{10, 20, 50, 100, 207\}$ / $5$ seeds \\
Total epochs / max batch size & $140$ / $128$ chunks ($512$ steps/chunk) \\
Base LR schedule & $2\times 10^{-4}$ ($5$-ep warmup, cosine to $0.1\times$) \\
Final $50$-episodic consolidation LR & Stage LR $10^{-4} \to 5\times 10^{-5}$ (end $5\times 10^{-6}$) \\
Shared-encoder freeze / LR & Frozen ep $1$--$40$; stage LR $10^{-5} \to 5\times 10^{-6}$ (end $5\times 10^{-7}$) \\
Scheduled teacher forcing & $0.5$ (epochs $1$--$5$), linear decay to $0.0$ (by epoch $30$) \\
$L^2$-SP regularization weight ($\lambda_{\mathrm{sp}}$) & $10^{-5}$ \\
\midrule
\multicolumn{2}{@{}l}{\textit{Evaluation \& retrieval-based MPC}} \\
Multi-start rollout sampling stride ($\mathcal{T}_i$) & $10$ ms (both devices) \\
MPC world-model ensemble ($M$) & $5$ (\textit{Encoder-only}, $K = 50$) \\
Planning horizon ($H$) / execution step & $20$ ms / $7$ ms (total window $200$ ms) \\
Candidate pool composition & Up to $21$ ($12$ near + $8$ diverse + $1$ hold) \\
Context distance threshold / bridge steps & $0.724$ ($95$th pct. of $5$-NN distances) / $2$-step linear transition \\
State-envelope bounds / uncertainty gate & $0.5$th--$99.5$th percentiles / $1.05\times$ hold SD \\
Safety fallback criterion & $< 2$ admissible non-hold candidates \\
\bottomrule
\end{tabular}
\end{table}
\clearpage
\bibliographystyle{unsrt}
\bibliography{references}

\begin{thebibliography}{10}

\bibitem{Ariola2008}
Marco Ariola and Alfredo Pironti.
\newblock {\em Magnetic Control of Tokamak Plasmas}.
\newblock Advances in Industrial Control. Springer, London, 2008.

\bibitem{Humphreys2007}
D.~A. Humphreys, J.~R. Ferron, M.~Bakhtiari, J.~A. Blair, Y.~In, G.~L. Jackson,
  H.~Jhang, R.~D. Johnson, J.~S. Kim, R.~J. LaHaye, J.~A. Leuer, B.~G.
  Penaflor, E.~Schuster, M.~L. Walker, H.~Wang, A.~S. Welander, and D.~G.
  Whyte.
\newblock Development of {ITER}-relevant plasma control solutions at {DIII-D}.
\newblock {\em Nuclear Fusion}, 47(8):943--951, 2007.

\bibitem{Coutlis1999}
A.~Coutlis, I.~Bandyopadhyay, J.~B. Lister, P.~Vyas, R.~Albanese, D.~J.~N.
  Limebeer, F.~Villone, and J.~P. Wainwright.
\newblock Measurement of the open loop plasma equilibrium response in {TCV}.
\newblock {\em Nuclear Fusion}, 39(5):663--683, 1999.

\bibitem{Albanese1998}
R.~Albanese and F.~Villone.
\newblock The linearized {CREATE-L} plasma response model for the control of
  current, position and shape in tokamaks.
\newblock {\em Nuclear Fusion}, 38(5):723--738, 1998.

\bibitem{Maljaars2015}
E.~Maljaars, F.~Felici, M.~R. de~Baar, J.~van Dongen, G.~M.~D. Hogeweij,
  P.~J.~M. Geelen, and M.~Steinbuch.
\newblock Control of the tokamak safety factor profile with time-varying
  constraints using {MPC}.
\newblock {\em Nuclear Fusion}, 55(2):023001, 2015.

\bibitem{Abbate2021}
J.~Abbate, R.~Conlin, and E.~Kolemen.
\newblock Data-driven profile prediction for {DIII-D}.
\newblock {\em Nuclear Fusion}, 61(4):046027, 2021.

\bibitem{Degrave2022}
Jonas Degrave, Federico Felici, Jonas Buchli, Michael Neunert, Brendan Tracey,
  Francesco Carpanese, Timo Ewalds, Roland Hafner, Abbas Abdolmaleki, Diego
  de~las Casas, Craig Donner, Leslie Fritz, Cristian Galperti, Andrea Huber,
  James Keeling, Maria Tsimpoukelli, Jackie Kay, Antoine Merle, Jean-Marc
  Moret, Seb Noury, Federico Pesamosca, David Pfau, Olivier Sauter, Cristian
  Sommariva, Stefano Coda, Basil Duval, Ambrogio Fasoli, Pushmeet Kohli, Koray
  Kavukcuoglu, Demis Hassabis, and Martin Riedmiller.
\newblock Magnetic control of tokamak plasmas through deep reinforcement
  learning.
\newblock {\em Nature}, 602(7897):414--419, 2022.

\bibitem{Seo2024}
Jaemin Seo, SangKyeun Kim, Azarakhsh Jalalvand, Rory Conlin, Andrew Rothstein,
  Joseph Abbate, Keith Erickson, Josiah Wai, Ricardo Shousha, and Egemen
  Kolemen.
\newblock Avoiding fusion plasma tearing instability with deep reinforcement
  learning.
\newblock {\em Nature}, 626(8000):746--751, 2024.

\bibitem{Wu2025}
Niannian Wu, Zongyu Yang, Rongpeng Li, Ning Wei, Yihang Chen, Qianyun Dong,
  Jiyuan Li, Guohui Zheng, Xinwen Gong, Feng Gao, Bo~Li, Min Xu, Zhifeng Zhao,
  and Wulyu Zhong.
\newblock High-fidelity data-driven dynamics model for reinforcement
  learning-based control in {HL-3} tokamak.
\newblock {\em Communications Physics}, 8(1):393, 2025.

\bibitem{Wu2026ZeroShot}
Niannian Wu, Rongpeng Li, ZongYu Yang, Muwen He, Qianyun Dong, Yong Xiao, Ning
  Wei, Yihang Chen, Bo~Li, Zhifeng Zhao, and Wulyu Zhong.
\newblock Plasma shape control via zero-shot generative reinforcement learning.
\newblock {\em Science China Technological Sciences}, 2026.
\newblock Accepted manuscript.

\bibitem{Wang2018}
Yuehang Wang, Bingjia Xiao, Lei Liu, and Yong Guo.
\newblock System identification for {EAST} plasma shape and position control.
\newblock {\em Fusion Engineering and Design}, 129:140--146, 2018.

\bibitem{Char2023}
Ian Char, Joseph Abbate, Laszlo Bardoczi, Mark Boyer, Youngseog Chung, Rory
  Conlin, Keith Erickson, Viraj Mehta, Nathan Richner, Egemen Kolemen, and Jeff
  Schneider.
\newblock Offline model-based reinforcement learning for tokamak control.
\newblock In Nikolai Matni, Manfred Morari, and George~J. Pappas, editors, {\em
  Proceedings of The 5th Annual Learning for Dynamics and Control Conference},
  volume 211 of {\em Proceedings of Machine Learning Research}, pages
  1357--1372. PMLR, 2023.

\bibitem{Yang2020Position}
Bin Yang, Zhenxing Liu, Xianmin Song, and Xiangwen Li.
\newblock Design of {HL-2A} plasma position predictive model based on deep
  learning.
\newblock {\em Plasma Physics and Controlled Fusion}, 62(12):125022, 2020.

\bibitem{Yang2020Vertical}
Bin Yang, Zhenxing Liu, Xianmin Song, Xiangwen Li, and Yan Li.
\newblock Modeling of the {HL-2A} plasma vertical displacement control system
  based on deep learning and its controller design.
\newblock {\em Plasma Physics and Controlled Fusion}, 62(7):075004, 2020.

\bibitem{Zhang2024}
Y.~C. Zhang, S.~Wang, Q.~P. Yuan, B.~J. Xiao, and Y.~Huang.
\newblock Real-time feedback control of $\beta_p$ based on deep reinforcement
  learning on {EAST}.
\newblock {\em Plasma Physics and Controlled Fusion}, 66(5):055014, 2024.

\bibitem{KatesHarbeck2019}
Julian Kates-Harbeck, Alexey Svyatkovskiy, and William Tang.
\newblock Predicting disruptive instabilities in controlled fusion plasmas
  through deep learning.
\newblock {\em Nature}, 568(7753):526--531, 2019.

\bibitem{Zhu2021}
J.~X. Zhu, C.~Rea, K.~Montes, R.~S. Granetz, R.~Sweeney, and R.~A. Tinguely.
\newblock Hybrid deep-learning architecture for general disruption prediction
  across multiple tokamaks.
\newblock {\em Nuclear Fusion}, 61(2):026007, 2021.

\bibitem{Zheng2023}
Wei Zheng, Fengming Xue, Zhongyong Chen, Dalong Chen, Bihao Guo, Chengshuo
  Shen, Xinkun Ai, Nengchao Wang, Ming Zhang, Yonghua Ding, Zhipeng Chen,
  Zhoujun Yang, Biao Shen, Bingjia Xiao, and Yuan Pan.
\newblock Disruption prediction for future tokamaks using parameter-based
  transfer learning.
\newblock {\em Communications Physics}, 6(1):181, 2023.

\bibitem{Shen2024}
Chengshuo Shen, Wei Zheng, Bihao Guo, Yonghua Ding, Dalong Chen, Xinkun Ai,
  Fengming Xue, Yu~Zhong, Nengchao Wang, Biao Shen, Binjia Xiao, Zhongyong
  Chen, Yuan Pan, and {J-TEXT Team}.
\newblock Cross-tokamak disruption prediction based on domain adaptation.
\newblock {\em Nuclear Fusion}, 64(6):066036, 2024.

\bibitem{Wang2019}
Zirui Wang, Zihang Dai, Barnab{\'{a}}s P{\'{o}}czos, and Jaime Carbonell.
\newblock Characterizing and avoiding negative transfer.
\newblock In {\em Proceedings of the IEEE/CVF Conference on Computer Vision and
  Pattern Recognition (CVPR)}, pages 11293--11302. IEEE, 2019.

\bibitem{Balestriero2025}
Randall Balestriero and Yann LeCun.
\newblock {LeJEPA}: Provable and scalable self-supervised learning without the
  heuristics, 2025.
\newblock arXiv preprint arXiv:2511.08544.

\bibitem{Maes2026}
Lucas Maes, Quentin {Le Lidec}, Damien Scieur, Yann LeCun, and Randall
  Balestriero.
\newblock {LeWorldModel}: Stable end-to-end joint-embedding predictive
  architecture from pixels, 2026.
\newblock arXiv preprint arXiv:2603.19312.

\bibitem{Cho2014GRU}
Kyunghyun Cho, Bart van Merri{\"e}nboer, Caglar Gulcehre, Dzmitry Bahdanau,
  Fethi Bougares, Holger Schwenk, and Yoshua Bengio.
\newblock Learning phrase representations using {RNN} encoder--decoder for
  statistical machine translation.
\newblock In Alessandro Moschitti, Bo~Pang, and Walter Daelemans, editors, {\em
  Proceedings of the 2014 Conference on Empirical Methods in Natural Language
  Processing ({EMNLP})}, pages 1724--1734, Doha, Qatar, October 2014.
  Association for Computational Linguistics.

\bibitem{Heiss2026FGE}
Cosmas Hei{\ss}, Antoine Merle, Francesco Carpanese, Federico Felici, Craig
  Donner, Stefano Marchioni, Alessandro Mari, and Olivier Sauter.
\newblock {FGE}: a fast free-boundary {Grad--Shafranov} evolutive solver.
\newblock {\em Plasma Physics and Controlled Fusion}, 68(4):045031, 2026.

\bibitem{Ding2026EXL50UFGE}
Siqi Ding, Xuanhe Wang, Pei Guo, Guoyang Shi, Changquan Yu, Yiting Wang,
  Xianming Song, Xiang Gu, Zhengyuan Chen, Lei Xing, Yapeng Zhang, Jianguo
  Chen, and Tianyuan Liu.
\newblock Advantage-level aggregation reinforcement learning for x-point target
  magnetic configuration control in an {EXL-50U} experiment-calibrated
  simulation environment, 2026.
\newblock arXiv preprint arXiv:2608.20834.

\bibitem{Zhong2024}
Wulyu Zhong and {HL-3 team}.
\newblock China's {HL-3} tokamak achieves {H}-mode operation with 1 {MA} plasma
  current.
\newblock {\em The Innovation}, 5(1):100555, 2024.

\bibitem{Liang2026}
Ying Hao~Matthew Liang, Valerian Hall-Chen, Terry Rhodes, Yumin Wang, and
  Yihang Zhao.
\newblock A doppler backscattering diagnostic for the {EXL-50U} spherical
  tokamak: Plasma considerations and preliminary quasioptical design.
\newblock {\em Fusion Engineering and Design}, 228:115770, 2026.

\bibitem{misra2020mish}
Diganta Misra.
\newblock Mish: A self regularized non-monotonic activation function.
\newblock In {\em Proceedings of the 31st British Machine Vision Conference
  (BMVC)}, 2020.

\bibitem{girshick2015fast}
Ross Girshick.
\newblock Fast {R-CNN}.
\newblock In {\em Proceedings of the IEEE International Conference on Computer
  Vision (ICCV)}, pages 1440--1448, 2015.

\bibitem{bengio2015scheduled}
Samy Bengio, Oriol Vinyals, Navdeep Jaitly, and Noam Shazeer.
\newblock Scheduled sampling for sequence prediction with recurrent neural
  networks.
\newblock In {\em Advances in Neural Information Processing Systems},
  volume~28, pages 1171--1179, 2015.

\bibitem{li2018explicit}
Xuhong Li, Yves Grandvalet, and Franck Davoine.
\newblock Explicit inductive bias for transfer learning with convolutional
  networks.
\newblock In {\em Proceedings of the 35th International Conference on Machine
  Learning (ICML)}, pages 2825--2834. PMLR, 2018.

\bibitem{chen1990nonlinear}
S.~Chen, S.~A. Billings, and P.~M. Grant.
\newblock Non-linear system identification using neural networks.
\newblock {\em International Journal of Control}, 51(6):1191--1214, 1990.

\bibitem{bai2018empirical}
Shaojie Bai, J.~Zico Kolter, and Vladlen Koltun.
\newblock An empirical evaluation of generic convolutional and recurrent
  networks for sequence modeling.
\newblock {\em arXiv preprint arXiv:1803.01271}, 2018.

\end{thebibliography}

\end{document}